\documentclass[letterpaper]{article}
\usepackage{aaai2026}
\usepackage{times}
\usepackage{helvet}
\usepackage{courier}
\usepackage[hyphens]{url}
\usepackage{graphicx}
\usepackage{natbib}
\usepackage{caption}
\usepackage{algorithm}
\usepackage{algorithmic}

\usepackage{newfloat}
\usepackage{listings}
\DeclareCaptionStyle{ruled}{labelfont=normalfont,labelsep=colon,strut=off}
\floatstyle{ruled}
\newfloat{listing}{tb}{lst}{}
\floatname{listing}{Listing}
\usepackage{pifont}
\usepackage{xcolor}
\usepackage{amsmath}
\usepackage{supertabular}
\usepackage{longtable}
\usepackage{fancyvrb}
\usepackage{multirow}
\usepackage{array}
\usepackage{makecell}
\usepackage{colortbl}
\usepackage{twemojis}

\newcommand{\citeposs}[1]{\citeauthor{#1}'s (\citeyear{#1})} 

\definecolor{custom_green}{RGB}{0, 160, 135}
\definecolor{amber}{RGB}{242, 173, 0}
\definecolor{custom_red}{RGB}{230, 75, 53}
\definecolor{lightgrey}{RGB}{175,175,175}

\newcommand*\bigred{\makebox[1em][c]{\color{custom_red}\ding{55}}}
\newcommand*\bigyellow{\makebox[1em][c]{\fontsize{11}{8}\selectfont\color{amber}\textbf{!}}}
\newcommand*\biggreen{\makebox[1em][c]{\color{custom_green}\ding{51}}}

\nocopyright
\title{Social Media Analysis in the Transformers Era: Insights and Recommendations from a COVID-19 Case Study on Multilingual Sentiment Analysis}
\author {
    Tristan Naidoo\textsuperscript{\rm 1},
    Neil Ferguson\textsuperscript{\rm 1},
    Jose Camacho-Collados\textsuperscript{\rm 2}
}
\affiliations {
    \textsuperscript{\rm 1}School of Public Health, Imperial College London, United Kingdom\\
    \textsuperscript{\rm 2}School of Computer Science and Informatics, Cardiff University, United Kingdom\\
    t.naidoo21@imperial.ac.uk, camachocolladosj@cardiff.ac.uk
}

\begin{document}

\maketitle

\begin{abstract}
Sentiment analysis is widely applied to social media data in interdisciplinary research, including public health. Despite recent advances in NLP, many such analyses still rely on traditional methods, such as lexicons, highlighting a disconnect between non-expert users and NLP research. To address this gap, we provide recommendations across various categories to support non-expert users in selecting appropriate methods. These recommendations are informed by a COVID-19 case study that we conducted, which reflects a real-world applied setting. Using a curated, multilingual dataset of annotated tweets, we compare various commonly used approaches, including those based on transformer-based language models. Our findings show that fine-tuned encoder LMs offer the strongest performance, while LLMs remain competitive when prompted effectively. However, amongst other requirements, fine-tuning encoder LMs depends on the availability of sufficient data and expertise. In their absence, LLMs offer a viable alternative.
\end{abstract}

\section{Introduction}
Recent advances in natural language processing (NLP) have made powerful language models increasingly accessible for interdisciplinary research. The introduction of the attention mechanism, and subsequently transformers, gave rise to general-purpose pre-trained language models that can be fine-tuned for specific tasks. This began with BERT-based encoder language models (encoder LMs) and has since evolved into the era of large language models (LLMs) \citep{devlin2019bert}. While LLMs initially required considerable resources and technical expertise to use, the ability to prompt a model and align its output with human expectations has opened new possibilities for researchers seeking a balance between performance and ease of use.

Advances in language models are relevant for sentiment analysis, a task with wide-ranging interdisciplinary applications, often focussed on social media data. In applied domains, more straightforward approaches such as lexicon-based methods remain common \citep{rodriguez2023review}. This reflects \citeposs{ohman-2021-validity} argument that accuracy is not the sole criterion when selecting a sentiment analysis method in interdisciplinary contexts; ease of use must also be considered. LLMs are well positioned to address both criteria, yet their adoption in applied settings has lagged behind their methodological development.

In this work, we aim to address this gap, focussing on the COVID-19 pandemic as an interdisciplinary case study. During the pandemic, social media served as a channel for expressing opinion and disseminating information \citep{DELOGU2025104888, szeto2024support}. This drove increased interest in the utility of social media in a public health context, with a wide range of applications including sentiment analysis \citep{terry2023role, tsao2021social}. Within this space, LLMs remain comparatively underexplored (see Section \ref{subsec:social_media_ph}). Given the globally unified focus and the scale of social media engagement during the pandemic, COVID-19 social media data are well suited to evaluating recent advances in multilingual sentiment analysis.

Using a manually curated dataset of COVID-19-related tweet sentiment, we empirically evaluate a range of models across three classes, namely lexicons, encoder LMs, and LLMs. These classes were selected based on their strong performance on social media benchmark tasks or their typical application in public health \citep{antypas-etal-2023-supertweeteval, braig2023machine}. Within the LLM class, we additionally explored optimal prompting strategies for sentiment analysis, including whether prompts should be given in English or in the language of the input data.

While LLMs are increasingly adopted as a general-purpose tool, they can be costly and time-consuming to run at scale, and for well-defined tasks, simpler models such as encoder LMs or lexicon-based approaches may offer comparable performance with substantially lower overhead. An open question, therefore, is how to weigh the range of practical considerations involved in choosing between model classes; this question motivates our cross-class comparison and the recommendations we derive from it.

A key aim of our work is to provide practical guidance and evidence-based recommendations on method selection for non-expert users. We derive these insights from our experience implementing a range of models in this social media case study.  To support this aim, our experimental design and data curation strategies are intentionally aligned with real-world conditions, reflecting typical constraints encountered in interdisciplinary contexts. With this in mind, we address the following research questions:

\begin{enumerate}
\item Which models are best for classifying multilingual Twitter sentiment across the following classes: lexicons, encoder LMs, and LLMs (both open-source and closed-source)?
\item What is the most effective prompting approach for multilingual sentiment analysis using LLMs?
\item What recommendations can help non-expert users understand the key considerations when choosing between models and applying them in practice?
\end{enumerate}

By addressing these questions, our work contributes to the literature in two ways. First, we provide a comparative empirical evaluation of three model classes for multilingual sentiment analysis, with a particular focus on LLMs. Second, we offer recommendations for non-expert users, outlining the key considerations that need to be understood when selecting and applying the most appropriate model for a given task.

\section{Related work}
\label{sec:related_work}
\subsection{Social media sentiment in public health}
\label{subsec:social_media_ph}
In their systematic review of 28 papers examining sentiment analysis across various infectious diseases from 1 January 2010 to 30 June 2020, \citet{alamoodi2021sentiment} found that 36\% of the studies employed lexicon-based methods, including four of the six COVID-19-related papers they reviewed. The remainder used either ML methods, hybrid approaches blending ML with lexicon-based methods, or fell into a residual category. Similarly, \citet{braig2023machine}, focusing specifically on COVID-19, reviewed 40 papers published between October 2019 and January 2022. They found that 43\% used deep learning and 40\% used ML-based methods, with the remaining 17\% using lexicon-based methods. Furthermore, they reported that 95\% of the studies focussed on English-language text. Consistent with this finding, there are limited examples of multilingual sentiment analysis studies in the public health literature \citep{machado2023volatility}.

The systematic reviews considered above predated the widespread adoption of LLMs, which likely explains their absence. However, even when extending the scope to literature published after these reviews, only one comprehensive LLM application relevant to COVID-19 was identified at the time of writing. \citet{espinosa2024llm} classified public stance and general sentiment towards vaccination in English tweets annotated by four experts. Against these expert labels, they compared six LLMs of varying parameter sizes under zero- and few-shot prompting. As baselines, they used crowdsourced annotation and VADER, a lexicon-based model widely used in public health social media applications \citep{alamoodi2021sentiment}. They found that the three best-performing LLMs (GPT-4, Llama 3 70B, and Mixtral 8x7B) achieved the highest accuracy under few-shot prompting, whereas in zero-shot settings crowdsourcing and VADER often performed best, outperforming the remaining three LLMs (GPT-3.5, Llama 3 8B, and Mistral 7B) in particular.

In a related public health application, \citet{elmitwalli2024enhancing} fine-tuned Flan-T5 for sentiment and intent classification of tobacco and e-cigarette tweets. They trained and evaluated the model using Low-Rank Adaptation (LoRA) on synthetic tweets generated by GPT-4o mini and validated by tobacco control specialists. They found that fine-tuning increased accuracy by a factor of 1.4 to 2.8 over the pre-trained baseline across all tasks. The fine-tuned models transferred well to real-world data, achieving similar accuracy, precision, recall, and F1 scores on tweets collected around the Ninth Conference of the Parties to the World Health Organization (WHO) Framework Convention on Tobacco Control (COP9).

\subsection{Modern sentiment analysis}
While the application of LLMs to sentiment analysis in public health remains sparse, there have been many general investigations, with the specific task varying in complexity \citep{zhong2023chatgptunderstandtoocomparative, wang2024chatgptgoodsentimentanalyzer}.

\citet{topal2024} evaluated both off-the-shelf and QLoRA fine-tuned versions of three open-source LLMs against encoder LMs on a variety of benchmark tweet classification tasks, using zero- and few-shot prompting. They found that Mistral 7B and Llama 3 8B delivered the strongest performance, and that QLoRA-based models performed comparably to those that underwent full fine-tuning.

In a broader investigation of the different types of sentiment analysis tasks, \citet{zhang-etal-2024-sentiment} conducted a systematic review and compared encoder-decoder LMs and LLMs (Flan-T5, Flan-UL2, GPT-3.5 turbo, and text-davinci-003) to na\"ive baselines and a fine-tuned smaller encoder-decoder LM, T5-large, across 13 English sentiment analysis tasks using accuracy and F1. Their findings indicated that LLMs performed well in zero-shot settings for simpler tasks and, within the confines of their experiment, consistently outperformed T5-large in few-shot settings. However, they noted the limitation that all datasets in their review were in English, and called for more multilingual and multicultural investigations to improve understanding of LLM performance.

While English sentiment analysis remains the dominant evaluation setting, related work has begun to examine whether these findings extend to multilingual contexts. \citet{filip2024finetuningmultilinguallanguagemodels} evaluated aspect-based sentiment on Czech, Slovak, Polish and Hungarian tweets about the Russia-Ukraine conflict. They fine-tuned encoder LMs (BERT, BERTweet) and LLMs  (Llama 2 7B, Llama 3 8B and Mistral 7B) using adapter-based fine-tuning, although the exact approach was not specified. Their results showed that Llama 2 7B approached then-state-of-the-art English performance, despite using substantially less training data than comparable multilingual fine-tuning work. More broadly, \citet{vajjala2025textclassificationllmera} compared zero-shot, few-shot, and fine-tuned approaches across 32 datasets spanning 8 languages. Their results highlight that no single approach dominates across tasks. Zero-shot prompting with GPT-4 and Aya-Expanse-8B outperformed classifiers trained on full labelled data for sentiment classification in terms of accuracy, but fine-tuned models, particularly fine-tuned BERT and instruction-tuned Qwen2.5-7B, proved stronger as task complexity and number of categories increased.

\citet{zhu-etal-2024-model} compared the cross-lingual transfer capabilities of open-source LLMs (Mistral 7B, Falcon 7B, Llama 2 7B and Llama 3 8B), closed-source LLMs (GPT-3.5 and GPT-4), and smaller pre-trained LMs, both encoder (mBERT and XLM-R variants) and encoder-decoder (mT5 variants), across English, Spanish, French and Chinese for utterance-level sentiment classification on human conversational transcript data, evaluated using F1. Prompts used English instructions throughout, but few-shot examples were given in the target language, creating a mixed-language setup. They observed that the smaller pre-trained LMs outperformed open-source, English-centric LLMs in the zero-shot setting, although the latter adapted well once few-shot target-language examples were introduced. GPT-3.5 and GPT-4 led overall in the zero-shot setting, but were outperformed in the few-shot setting by several fine-tuned open-source models, including both LLMs and smaller pre-trained LMs. 

Similarly, \citet{kanayama-etal-2024-incorporating} constructed prompts with English instructions and target-language input for binary sentiment classification across 15 languages, evaluated using F1. They augmented prompts with lexical and syntactic cues, adding hints when polar words or phrases were detected using an external sentiment extractor \citep{kanayama-iwamoto-2020-universal}. This improved all six models tested, with the encoder-decoder LMs (Flan-T5 and MT0) seeing the largest gains, while the larger LLMs (Llama 2 70B, Mixtral 8x7B, and Llama 3 70B) showed smaller absolute improvements given their stronger baselines. Flan-UL2, also an encoder-decoder LM, gained little because it did not consistently recognise the added hints. Overall, they found that external sentiment cues compensated for gaps in LM linguistic knowledge, though better prompting techniques may be needed for all models to use such hints reliably.

Collectively, these studies underscore the additional complexity of multilingual sentiment classification, particularly the extra care required in prompt design. Moreover, in many cases, this literature demonstrates the potential of LLMs as sentiment classifiers and highlights the need for further work applied to diverse datasets as support.

\section{Data}
\label{sec:data}
In this work, we analysed geotagged tweets written in the primary official language of the country in which they were posted. We focussed on eight European countries: Germany, France, Italy, Poland, Portugal, Spain, the Netherlands, and the United Kingdom (UK). We assumed that using the official language\footnote{For the UK and Germany, English and German function as the de facto official languages, while in the remaining countries the official languages are de jure.} of each country captured a broader and more representative user base, including both urban and rural populations \cite{sohail2025geospatial}. 

Using the Twitter (now X) Academic Application Programming Interface (API) v2, we collected a total of 4,813,344 distinct tweets from 626,122 distinct authors, spanning the period from 1 January 2020 to 30 January 2022. The collection was based on a comprehensive list of COVID-19-related search terms, carefully curated by a public health expert for each country and language. To evaluate model performance, we manually curated an ad hoc annotated dataset from the larger collection. This dataset covers a range of search terms chosen to capture diverse discussions related to COVID-19. Details on the selection process and search terms are provided in Appendix \ref{apx:search_terms}.

\textbf{Data Annotation} We sampled 463 English tweets from the UK, selecting 0.025\% of tweets per search term. Three native English speakers with varying levels of COVID-19 knowledge annotated each tweet as negative, neutral, or positive using the annotation guidelines.

All annotators agreed that three tweets were not in English, leaving 460 tweets. Complete agreement among the three annotators was reached for 59\% of tweets, and overall inter-rater reliability was moderate (Fleiss' $\kappa$=0.57; class-specific $\kappa$: negative=0.70, neutral=0.38, positive=0.60). Final sentiment labels were assigned by majority vote where possible, which produced labels for 97\% of tweets. Fourteen tweets had no majority sentiment label, and a further 16 lacked a majority decision on COVID-19 relevance or UK relevance. As annotators were unable to resolve disagreements through discussion, these 30 tweets were excluded from the final annotated dataset.

For the remaining seven languages, we obtained one annotator per language. Each annotator was a native speaker with public health expertise and local knowledge of the relevant country's context. Due to annotator time constraints, we sampled a fixed set of 300 tweets for each language. Annotation guidelines and annotator details are provided in Appendix \ref{apx:annot}.

To assess the implications of single-annotator labelling, we obtained additional annotations from a second domain expert for French and German, using the same annotation guidelines and the full 300-tweet evaluation sample for each language. Inter-annotator agreement was moderate (Cohen's $\kappa$=0.64 for French and $\kappa$=0.50 for German), in line with the Fleiss' $\kappa$ observed for English. Disagreements were concentrated at the neutral boundary. Of all disagreements, 84.5\% (82/97) in German and 82.9\% (58/70) in French were between the neutral class and either positive or negative, rather than between positive and negative. This pattern was consistent with the 84.5\% (328/388) observed across the three pairwise comparisons among English annotators.

This indicates that annotation uncertainty from single-annotator labelling primarily affects neutral-boundary cases, which are often subjective and where disagreement is expected even among multiple annotators. \citet{espinosa2024llm} report a similar pattern in their stance and sentiment annotation by four domain experts, with full agreement reached on only 37\% of tweets and disagreements concentrated at the neutral boundary, reinforcing the difficulty of resolving these cases. We acknowledge that single-annotator labelling is a limitation. However, since this boundary disagreement is unlikely to be resolved even with multiple annotators, and given the difficulty of recruiting additional native-speaker experts with public health and local contextual knowledge for each language, we retained the single-annotator design for the remaining languages.

The final annotated dataset comprises 2,530 tweets: 430 English tweets and 300 tweets for each of the remaining seven languages. Its composition is shown in Table \ref{tab:annot_dataset}.

\setlength{\tabcolsep}{1mm}
\begin{table}[!ht]
\begin{center}
\begin{tabular}{|l|l|r|r|r|r|r|}
  \hline
   Country & Language & NT & ST & Neg & Neu & Pos \\ 
    \hline
    \hline
  Germany & German & 300 & 31 & 0.51 & 0.29 & 0.20 \\ 
  France & French & 300 &  36  & 0.47 & 0.30 & 0.24 \\ 
  Italy & Italian & 300 &  38  & 0.40 & 0.51 & 0.09 \\ 
  Netherlands & Dutch & 300 &  29  & 0.38 & 0.40 & 0.22 \\ 
  Poland & Polish & 300 & 21 & 0.52 & 0.27 & 0.22 \\ 
  Portugal & Portuguese & 300 & 23 & 0.49 & 0.38 & 0.13\\ 
  Spain & Spanish & 300 & 28 & 0.46 & 0.28 & 0.26 \\  
  United Kingdom & English & 430 & 34 & 0.39 & 0.27 & 0.34 \\
  \hline
  Total & - & 2530 & 197 & 0.45 & 0.33 & 0.22 \\ 
   \hline
\end{tabular}

\caption{Summary of the annotated dataset by country. Note that the total row shows the distinct number of search terms. Columns (left to right): number of tweets (\texttt{NT}) ;  number of search terms (\texttt{ST}); and proportion of negative (\texttt{Neg}), neutral (\texttt{Neu}), and positive (\texttt{Pos}) tweets.}
\label{tab:annot_dataset}
\end{center}
\end{table}

\section{Methodology}
\label{sec:meth}
To investigate which model is best suited for classifying multilingual Twitter sentiment and to provide practical recommendations for model selection, we considered three broad classes of models: lexicon-based approaches, encoder LMs, and LLMs. Within each class, we considered off-the-shelf models and, for encoder LMs and LLMs, we also considered fine-tuned versions. Based on the literature reviewed in Section \ref{sec:related_work}, these model classes are widely applied in sentiment analysis, with lexicon-based approaches and encoder LMs more strongly represented than LLMs in public health research.

\textbf{(1) Lexicon}
We employed a single lexicon model, VADER \cite{hutto2014vader}. We used the same classification thresholds as the original authors: tweets with a compound score $\leq -0.05$ were classified as negative, those with a score $> -0.05$ and $< 0.05$ as neutral, and those with a score $\geq 0.05$ as positive. However, we acknowledge that others, such as \citet{espinosa2024llm}, have used different thresholds.

For non-English tweets, we first translated them into English using the Google Translate API and then applied an English lexicon. To our knowledge, adapted lexicons are not available for all eight languages, motivating our use of translation for consistency. Where translated lexicons were available (German, French, Italian, and Portuguese), we additionally evaluated these implementations to assess whether the translation-first approach negatively impacted VADER's performance \cite{tymann2019gervader, martinis2022}.

\textbf{(2) Encoder}
We considered two encoder LMs specialised on social media: Bernice and Twitter XLM-RoBERTa (XLM-T) \cite{delucia-etal-2022-bernice, barbieri-etal-2022-xlm}. These represent the trained-from-scratch and fine-tuned domain-specific encoders. We used two versions of XLM-T. The first, which we will denote as XLM-T$_\text{SENT}$, is an XLM-RoBERTa (XLM-R) model trained on approximately 198 million tweets and fine-tuned for sentiment analysis \cite{loureiro-etal-2022-timelms}. The sentiment fine-tuning included six of the eight languages in our dataset (English, French, German, Italian, Portuguese, and Spanish). The second, which we will denote as XLM-T$_\text{LARGE}$, is a larger XLM-R model and was retrained on over one billion tweets from various languages up until December 2022; however, unlike XLM-T$_\text{SENT}$, it does not include a sentiment classification head. Bernice is also a multilingual XLM-R model. However, rather than fine-tuning an existing language model, it was trained from scratch on 2.5 billion tweets, using a tweet-specific tokenizer. 
To use Bernice and XLM-T$_\text{LARGE}$ in a sentiment classification setting, we randomly initialised a classification head and fine-tuned the model. The existing classification head of XLM-T$_\text{SENT}$ was also fine-tuned, with the original off-the-shelf model serving as a baseline against which the effect of fine-tuning was assessed. A softmax activation was applied at the final layer of the classification head, with the argmax taken as the predicted sentiment class. 

\textbf{(3) LLMs}
In the LLM model class, we considered both open-source models and, due to cost constraints, a single closed-source model. Among the open-source models, we evaluated Llama 3 8B, Llama 3.1 8B, and Mistral v0.3 7B \citep{grattafiori2024llama3herdmodels, jiang2023mistral7b}. For the closed-source model, we chose \texttt{gpt-4o-mini-2024-07-18}, as this was most comparable in size to the other LLMs used \citep{zeff2024}. As LLMs output free text, we applied a post-processing rule to map responses to a sentiment class; we searched for the first match of either negative, neutral, or positive (across all languages), and if no match was found, we classified the tweet as neutral as a conservative fallback. LLMs were fine-tuned using QLoRA \citep{dettmers2023qloraefficientfinetuningquantized}, with the quantisation configuration given in Appendix \ref{apx:hp_tuning}. Fine-tuning was limited to Llama 3 8B and Mistral v0.3 7B, with Llama 3.1 8B omitted due to computational constraints. Both models were fine-tuned using the zero-shot prompt with country-specific instructions and then evaluated with all ten prompt variants (Table \ref{tab:prompts}).

\textbf{LLM prompting strategy}
In addition to fine-tuning, we evaluated LLMs through prompting-based inference using three strategies: \texttt{zero-shot}, \texttt{few-shot}, and a longer \texttt{annotation} prompt based on the instructions given to human annotators. Although the prompts varied in the amount of context provided, each asked the model to classify tweets as negative, neutral, or positive. Further details on the prompting strategies and prompt text are provided in Appendix \ref{apx:sent_prompts}.

To better understand the impact of tweet selection in few-shot prompts and to ensure a fair comparison with the encoder cross-validated accuracy, we adopted the following few-shot prompting scheme. Using five-fold cross-validation with an 80:20 train-test split per fold, we selected country-specific negative, neutral, and positive tweets from the training set and evaluated the model on the corresponding test set. These tweets were country-specific both in language and in context. We refer to these prompts as \texttt{dynamic}, as they rely on country-specific tweets that change across folds. As an illustrative example, the UK tweets used in the dynamic prompts for each fold are provided in Appendix \ref{apx:prompts_per_fold}.

In the multilingual setting, we examined the impact of prompt language. For each prompt, the instructions were provided in both English and the country-specific language of the tweet being evaluated. The English prompt variants are indicated by either appending \texttt{[en]} to the prompt name or by adding \texttt{en} as a subscript. In dynamic prompts, the example tweets always remained in the country-specific language. Consequently, to disentangle the effect of instruction language from the effect of country-specific tweet content, we created a second version of the few-shot and annotation prompts. In this version, we used a fixed set of tweets from the UK, identical to those shown to the annotators. We refer to these prompts as \texttt{static}, since the same tweets were used for all countries. For the country-specific static prompts, the entire prompt (including the example tweets) was translated into the language of the tweets being evaluated. To account for the inherent stochasticity of LLM generation, we ran static prompts (including zero-shot) five times. The complete set of prompts and their differences are presented in Table \ref{tab:prompts}, while dataset differences in run configurations for each prompt are detailed in Appendix \ref{apx:run_config}.

As an additional assessment, we evaluated how the choice of example tweets affected model performance in the dynamic prompts. To contextualise these results and account for both fold-level variation and the inherent stochasticity of LLM generation, we used static prompts as a baseline. To generate a comparable result set, one fold was sequentially selected from each of the five static runs to construct a static dataset comprising five folds. This static fold dataset was used solely to examine the impact of example selection and provided additional motivation for running the static prompts five times; however, we note that only few-shot and annotation prompts are included in this assessment.

\begin{table}[ht!]
\centering
{
\begin{tabular}{|l|l|l|l|l|}
  \hline
Prompt name & Instruction & Tweet & Context \\ 
  \hline
   \hline
    Zero-shot & multiple & - & - \\
    Zero-shot [en] & English & - & - \\
    \arrayrulecolor{lightgrey}\hline\arrayrulecolor{black}
    Few-shot (static) & multiple & multiple & generic \\
    Few-shot (static)[en] & English & English & generic \\
    Few-shot (dynamic) & multiple & multiple & country \\ 
    Few-shot (dynamic)[en] & English & multiple & country \\ 
    \arrayrulecolor{lightgrey}\hline\arrayrulecolor{black}
    Annotation (static) & multiple & multiple & generic \\
    Annotation (static)[en] & English & English & generic \\
    Annotation (dynamic) & multiple & multiple & country \\ 
    Annotation (dynamic)[en] & English & multiple & country \\ 
  \hline
\end{tabular}}
\caption{The different prompt combinations used. Instruction and Tweet refer to the language of each component, and context refers to whether the tweet used in the example is generic or country-specific.}
\label{tab:prompts}
\end{table}

\textbf{Hyperparameter tuning}
For both encoder LMs and LLMs, fine-tuned models were trained and evaluated using Ray Tune under the same five-fold cross-validation scheme described for LLM prompting above \citep{liaw2018tune}. The same fold splits were used across all fine-tuned models, and final performance was computed as the average across test folds. We denote all fine-tuned models by adding the superscript $^\text{FT}$ to their names. Search spaces and per-fold optimal configurations are reported in Appendix \ref{apx:hp_tuning}.

Encoder LMs were tuned over the learning rate, batch size, and number of epochs using random search, optimising the validation F1 score. For LLMs we tuned three groups of hyperparameters: the same encoder LM optimisation hyperparameters; LoRA-specific hyperparameters (dropout, alpha, and rank $r$); and generation temperature. The LLM search space was sampled using the Tree-structured Parzen Estimator (TPE) algorithm via Optuna \cite{akiba2019optuna}. We optimised mean classification accuracy rather than mean token accuracy, since the positive and negative output words share token-level substrings within each language. For example, English \textit{positive} and \textit{negative} share the suffix \textit{-tive}, and Spanish \textit{positivo} and \textit{negativo} share \textit{-tivo}; a similar pattern holds across all languages we consider.

\section{Results}
\subsection{The best-performing model}
\label{subsection:rq1}
Our first research question asked which model performed best at classifying multilingual Twitter sentiment, comparing lexicons, encoder LMs, and LLMs across a range of metrics. Table \ref{tab:best_results} presents all models in descending order of F1 score, with metrics averaged across runs or folds as applicable (see Appendix \ref{apx:evaluation metrics} for metric definitions). For clarity, only the best-performing prompt per LLM is included in this comparison. Differences in performance across various prompting strategies are discussed in Section \ref{subsection:rq2}.

\begin{table*}[!ht]
\centering
\begin{tabular}{|l|l|l|r|r|r|r|r|}
  \hline
Model name & Model class & Prompt & F1 & Accuracy & Precision & Recall & Crossover\\ 
  \hline
  \hline
  XLM-T$_\text{LARGE}^\text{FT}$ 560M & Encoder LM & - & \textbf{0.71} & \textbf{0.75} & 0.73 & \textbf{0.71} & 0.05 \\ 
  Mistral v0.3$^\text{FT}$ 7B & LLM & Annotation (dynamic)[en] &  0.70 & 0.72 & 0.71 & \textbf{0.71} & 0.04 \\ 
  Bernice$^\text{FT}$ 280M & Encoder LM &  - & 0.70 & 0.74 & 0.71 & 0.70  & 0.06 \\ 
  GPT-4o mini & LLM & Annotation (dynamic) & 0.69 & 0.73 & \textbf{0.74} & 0.69 & \textbf{0.02} \\ 
  XLM-T$_\text{SENT}^\text{FT}$ 280M & Encoder LM & - & 0.67 & 0.72 & 0.68 & 0.68 & 0.07 \\ 
  Llama 3.1 8B & LLM & Annotation (dynamic)[en] & 0.67 & 0.71 & 0.70 & 0.68 & 0.05  \\ 
  Llama 3$^\text{FT}$ 8B & LLM & Annotation (dynamic)[en] & 0.66 & 0.68 & 0.67 & 0.69 & 0.06 \\ 
  Llama 3 8B & LLM & Annotation (dynamic) & 0.65 & 0.68 & 0.69 & 0.68 & 0.05 \\ 
  Mistral v0.3 7B & LLM & Annotation (dynamic)[en] & 0.63 & 0.66 & 0.65 & 0.65 & 0.04\\ 
  XLM-T$_\text{SENT}$ 280M &  Encoder LM & - & 0.59 & 0.63 & 0.62 & 0.60 & 0.07 \\ 
  VADER & Lexicon & - & 0.48 & 0.50 & 0.51 & 0.52 & 0.18 \\ 
   \hline
\end{tabular}
\caption{Macro-averaged classification metrics across all runs of applying each model to the annotated dataset, sorted by F1. For each LLM, only results for the best-performing prompt are shown. The crossover column represents the proportion of misclassification from negative to positive and vice versa.}
\label{tab:best_results}
\end{table*}

Overall, LLMs and encoder LMs (F1=0.67) performed similarly, with encoder LMs achieving an F1 score only 0.002 higher than that of LLMs. By contrast, VADER, the lexicon-based approach, was the poorest performer (F1=0.48). Its weak performance was mainly attributable to an overestimation of positive tweets: it classified 44\% as positive, double the true proportion, and recorded a misclassification rate between the positive and negative classes 2.73 times that of the next closest model, XLM-T$_{\text{SENT}}$ (18.3\% vs.\ 6.7\%). For the four non-English languages with translated lexicons, the translation-first approach performed comparably to or better than these lexicons on all evaluated metrics (see Appendix \ref{apx:comp_vader}). These results suggest that VADER's poor performance was not a consequence of using a translation-first approach.

We next examined differences in performance across model sizes and training strategies among encoder LMs. Overall, XLM-T$_{\text{LARGE}}^\text{FT}$ was the best-performing model, with comparably high performance across all countries. Bernice$^\text{FT}$ performed similarly but was less precise and recalled fewer correct examples. In contrast, XLM-T$_{\text{SENT}}$, the only off-the-shelf encoder LM, was the weakest transformer-based model and was outperformed by all LLMs. To assess the impact of fine-tuning, we compared the XLM-T$_{\text{SENT}}$ model with its fine-tuned variant. Fine-tuning the classification head increased the F1 score by 0.08, but the model remained the weakest encoder LM.

Across all LLMs, the fine-tuned version of Mistral v0.3 7B was the top-performing model, closely followed by GPT-4o mini, which had the lowest crossover proportion of any model. Performance among the remaining LLMs was generally comparable. In 99.55\% of LLM responses, the model returned a valid classification label. A further 0.23\% contained a label within a longer word (e.g., ``neutrale''), and the remaining 0.22\% contained no label and were assigned neutral (see Appendix \ref{apx:output_len} for more details).

The impact of fine-tuning LLMs on performance varied across models. For the Llama suite, we chose to fine-tune Llama 3, as it performed better on average across all prompts (F1=0.61 compared with 0.59 for Llama 3.1). The optimally prompted off-the-shelf Llama 3 model (F1=0.65) was narrowly outperformed by its fine-tuned counterpart (F1=0.66). However, this was not consistent across all prompt types and in many cases the fine-tuned model performed worse  (see Table \ref{tab:all_results}). In contrast, fine-tuning had a substantial effect on Mistral v0.3 7B, increasing the F1 score by 0.07 compared to its best off-the-shelf result.

With the exception of VADER, model predictions were, on average, aligned with the distribution of the annotated dataset. However, four models exhibited a drift towards particular classes compared to the true distribution. Llama 3.1 drifted towards the negative class, Llama 3$^\text{FT}$ towards positive, and both XLM-T$_{\text{SENT}}$ and GPT-4o mini towards neutrality (see Table \ref{tab:predicted_props} for proportions). However, this general alignment did not translate to equal performance across countries.

\begin{figure}[!ht]
    \centering
    \includegraphics[width=1\linewidth]{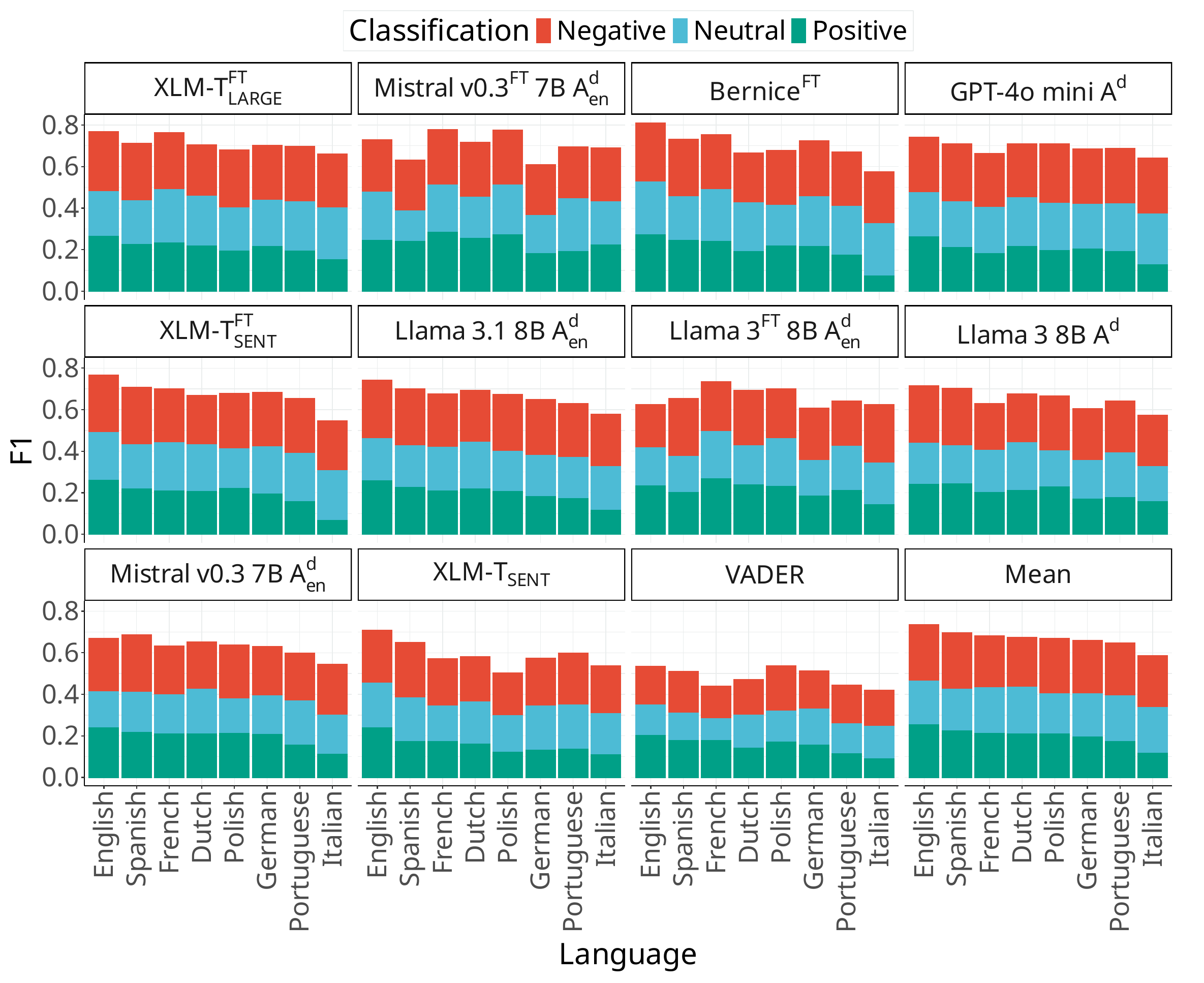}
    \caption{Macro-averaged F1 scores stratified by country and constituent class score for each model. For each LLM, only results for the best-performing prompt are shown. Prompt legend:  $A^{d}_{en}$: Annotation (dynamic)[en] and $A^{d}$: Annotation (dynamic); $^{FT}$ indicates that a model was fine-tuned.}
    \label{fig:rq1_results}
\end{figure}

\textbf{Results by country}
A more detailed presentation of model results is provided in Figure \ref{fig:rq1_results}, which shows macro-averaged F1 scores stratified by their constituent classes across countries. Overall, models performed best at identifying negative tweets (F1, mean ($\mu$)=0.75; standard deviation ($\sigma$)=0.08) followed by neutral ($\mu$=0.62; $\sigma$=0.09) and positive ($\mu$=0.59; $\sigma$=0.14). When stratified by country, model performance was lowest on tweets in Italian ($\mu$=0.58; $\sigma$=0.19) and highest on tweets in English ($\mu$=0.71; $\sigma$=0.10).

A potential driver of the weak model performance on Italian tweets is the highly skewed distribution of annotated sentiment labels for this language, which contains a high proportion of neutral and relatively few positive tweets (Table \ref{tab:annot_dataset}). Consistent with this interpretation, an examination of model performance on the Italian subset shows that XLM-T$_{\text{SENT}}^{\text{FT}}$ and Bernice$^\text{FT}$ misclassified 78\% and 74\% of positive tweets, respectively, primarily as neutral. Further evidence of this bias towards neutrality emerges when comparing the pre- and post-fine-tuning versions of XLM-T; fine-tuning resulted in a 45\% increase in Italian tweets classified as neutral.

These results indicate that, although overall model performance can be strong, substantial differences exist across model architectures. In the next section, we focus specifically on LLMs, examining how prompt design and instruction language affected performance.

\subsection{Variation in LLM performance by type of prompt}\label{subsection:rq2}
To identify the most effective prompt, we evaluated performance across a range of experiments. Differences across prompts by language and sensitivity to the specific tweet example are presented here, while additional results on relative prompt performance and model responses are provided in Appendices \ref{apx:rel_perf} and \ref{apx:output_len}, respectively. For each prompt, we tested both an English version and a country-specific language version, as described in Section \ref{sec:meth}.

\begin{figure}[!ht]
    \centering
    \includegraphics[width=\linewidth]{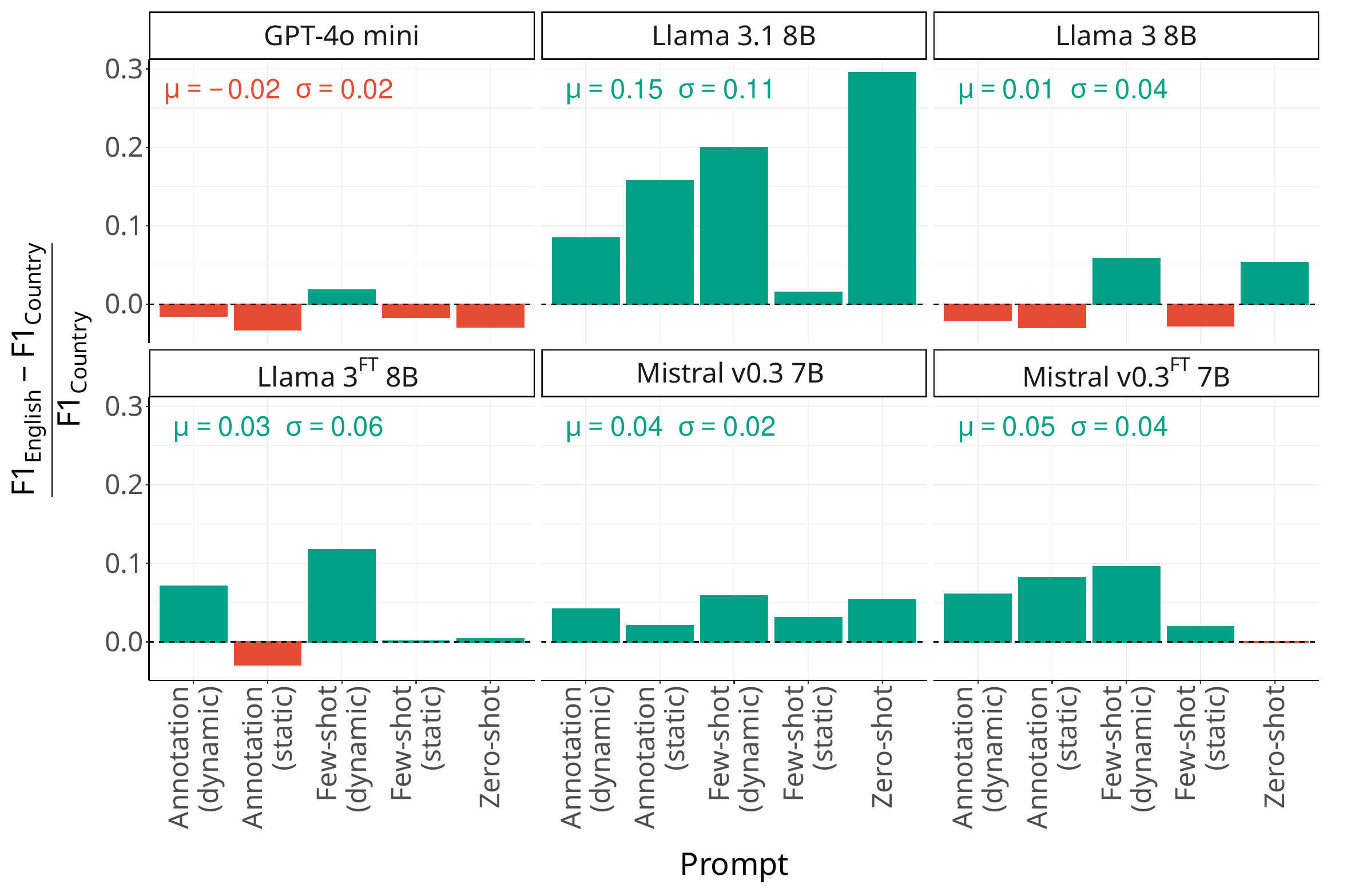}
    \caption{Comparison of the mean F1 performance across all countries excluding the UK, contrasting English and country-specific language prompt variants, stratified by prompt for each model. Overlaid text indicates the average performance across all prompts. Colour indicates which language variant performed better: green denotes English, and red denotes the country-specific language.}
    \label{fig:eng_not_comparison}
\end{figure}

\textbf{Differences across prompts by language}
Figure \ref{fig:eng_not_comparison} compares, for each model, how English prompts performed relative to their country-specific counterparts, stratified by prompt type. Except for GPT-4o mini, all off-the-shelf models performed better with English zero-shot prompts. On average, English prompts exceeded country-specific language prompts by 4\% in F1 score ($\sigma$=7\%). GPT-4o mini instead favoured country-specific language prompts ($\mu$=2\%). The largest contributor to the overall English advantage was Llama 3.1 ($\mu$=15\%). Llama  3.1 was also the most variable model in this comparison ($\sigma$=11\%), whereas Mistral v0.3 7B and GPT-4o mini were the most consistent ($\sigma$=2\%).

The distinction between static and dynamic prompts is noteworthy. In few-shot settings, dynamic prompts consistently favoured English over country-specific instructions, though to varying degrees. A similar but less pronounced pattern was observed with dynamic annotation prompts. However, within annotation prompts this trend did not hold for all models, as Llama 3 and GPT-4o mini performed better with country-specific instructions.

In contrast, for static prompts, language had less impact. With static annotation prompts, an equal number of models favoured English and country-specific instructions, though those favouring English did so more strongly. For few-shot static prompts and zero-shot prompts, the differences across languages were minor; the exception was Llama 3.1 on zero-shot prompts. Among the open-source LLMs, most favoured English, whereas GPT-4o mini maintained a preference for country-specific languages.

Fine-tuning did not alter the overall trend between English and country-specific prompts. However, it amplified the English advantage for dynamic prompts, most notably for Llama 3, while reducing language differences in static few-shot and zero-shot prompts.

\textbf{Sensitivity to tweet example} In addition to prompt complexity and language, we examined the impact of example choice in few-shot setups. To assess variability across examples, we calculated the standard deviation of F1 scores across dynamic and static prompts. The results are shown in Table \ref{tab:fold_var}. The largest difference in standard deviation was observed for Llama 3 8B (0.011 F1). However, this difference was not large enough to indicate that the specific tweet used as an example substantially affects performance. Thus, the inclusion of a country-specific example was important, but the exact tweet itself was not.

\begin{table}[!ht]
\centering
\begin{tabular}{|l|r|r|}
  \hline
Model name & Dynamic & Static \\ 
  \hline
  \hline
    GPT-4o mini & 0.064 & 0.062  \\ 
    Llama 3 8B & 0.065 & 0.054 \\ 
    Llama 3.1 8B & 0.065 & 0.064 \\ 
    Mistral v0.3 7B  & 0.059 & 0.061 \\ 
   \hline
\end{tabular}
\caption{Comparison of F1 score standard deviations for dynamic and static prompts across both English and country-specific language variants. Note, zero-shot prompts are excluded from this analysis.
}
\label{tab:fold_var}
\end{table}

\subsection{Recommendations for the non-expert user}
\label{subsec:recos}
A key goal of this research, using our COVID-19 case study, is to share our experience and provide recommendations for conducting sentiment analysis for non-expert users. We consider non-expert users to span a broad spectrum, ranging from individuals with some knowledge of sentiment analysis to those with basic coding skills (in Python or a similar language), although they may not have prior experience with NLP techniques. Moreover, while our analysis was specific to classifying sentiment polarity, many of these insights and recommendations can be extended to other NLP classification tasks, in particular for social media analysis.

Table \ref{tab:recos} summarises our experiences of applying each model class across the following categories: accuracy, runtime, ease of use, versatility, data required, data privacy, and cost. Each category is accompanied by a quantitative or qualitative justification or description based on our practical experience. We stratified the model classes by fine-tuning status and, where relevant, additionally by open- or closed-source status. This table allows users to compare model classes on the categories most relevant to their requirements and select the most appropriate one accordingly.

\begin{table*}[t!]
    \centering
    \small
    \hfill
    \begin{tabular}{@{}llllll@{}}
        {\color{custom_green}\ding{51}} & Recommended &
        {\color{amber}\textbf{!}} & Caution &
        {\color{custom_red}\ding{55}} & Not recommended
    \end{tabular}
    \vspace{0.4em}
    \setlength{\tabcolsep}{3pt}
    \renewcommand{\arraystretch}{1.4}
    \begin{tabular}{|l|l|l|l|*{7}{>{\centering\arraybackslash}p{1.35cm}|}}
        \hline
        \multicolumn{4}{|c|}{\textbf{Model specifications}}
        & \multicolumn{7}{c|}{\textbf{Rankings}} \\
        \hline
        \makecell[l]{Model class}
        & \makecell{Open-\\source}
        & \makecell{Fine-\\tuned}
        & \makecell[l]{Example}
        & \makecell{Accuracy}
        & \makecell{Runtime}
        & \makecell{Ease\\of use}
        & \makecell{Versatility}
        & \makecell{Data\\required}
        & \makecell{Data\\privacy}
        & \makecell{Cost} \\
        \hline
        \hline
        Lexicon & Yes & No & VADER & \bigred    & \biggreen  & \biggreen  & \bigred    & \biggreen & \biggreen & \biggreen \\
        \arrayrulecolor{lightgrey}\hline\arrayrulecolor{black}
        Encoder LM & Yes & No & XLM-T & \bigyellow & \biggreen  & \biggreen  & \bigred    & \biggreen & \biggreen & \biggreen \\
        Encoder LM$^\text{FT}$ & Yes & Yes & XLM-T$^\text{FT}$ & \biggreen  & \biggreen  & \bigyellow & \bigyellow & \bigred   & \biggreen & \biggreen \\
        \arrayrulecolor{lightgrey}\hline\arrayrulecolor{black}
        LLM$_{\text{open}}$ & Yes & No & Mistral v0.3 & \bigyellow & \bigyellow & \bigyellow & \biggreen  & \biggreen & \biggreen & \bigyellow \\
        LLM$_{\text{open}}^\text{FT}$ & Yes & Yes & Mistral v0.3$^\text{FT}$ & \biggreen  & \bigyellow & \bigred    & \bigyellow & \bigred   & \biggreen & \bigyellow \\
        LLM$_{\text{closed}}$ & No  & No & GPT-4o mini & \biggreen  & \bigyellow & \biggreen  & \biggreen  & \biggreen & \bigred   & \bigred \\
        \hline
    \end{tabular}
    \caption{Red-Amber-Green (RAG) assessment of model suitability across practical deployment criteria. Ratings are based on the models evaluated in this study and combine quantitative performance with qualitative considerations. In the model class column, superscripts and subscripts are included only where needed to differentiate variants within a model class; $^\text{FT}$ indicates fine-tuned models.}
    \label{tab:recos}
\end{table*}

\textbf{Accuracy} is based on the general performance across a range of metrics (Table \ref{tab:best_results}). Fine-tuned encoder LMs were the best performing according to F1, with the closed-source LLM and fine-tuned LLMs yielding similar scores. Not all open-source LLMs performed well and the worst performers were similar to the off-the-shelf encoder-based sentiment model. Finally, the lexicon approach performed the worst by a large margin (F1=0.48). For more information on this category, refer to Section \ref{subsection:rq1} where it is discussed in detail.

\textbf{Runtime} is a key consideration when running models. To assess this, runtime was measured on the classification of 2,530 tweets; for LLMs, the value reported corresponds to the prompt yielding the highest F1 score. Runtime is defined as the wall-clock time, measured in seconds, from program start to completion. Although central processing unit (CPU) and graphics processing unit (GPU) execution times would more precisely capture computational workload, wall time provides a practical and representative metric for comparison. 

All models, with the exception of VADER and GPT-4o mini, were run on a server equipped with three dedicated NVIDIA RTX A5000 GPUs (24GB VRAM each), an AMD EPYC 7542 32-core CPU, and 504 GB DDR4 RAM. VADER was run on a laptop equipped with an 11th Gen Intel(R) Core(TM) i7-1185G7 @ 3.00 GHz processor and 15.3 GB of DDR4 RAM, with the API calls for GPT-4o mini made from the same machine. We assumed that processing time was not a bottleneck for either model and, consequently, that running on a laptop did not affect runtime.

\begin{figure}[!ht]
    \centering
    \includegraphics[width=1\linewidth]{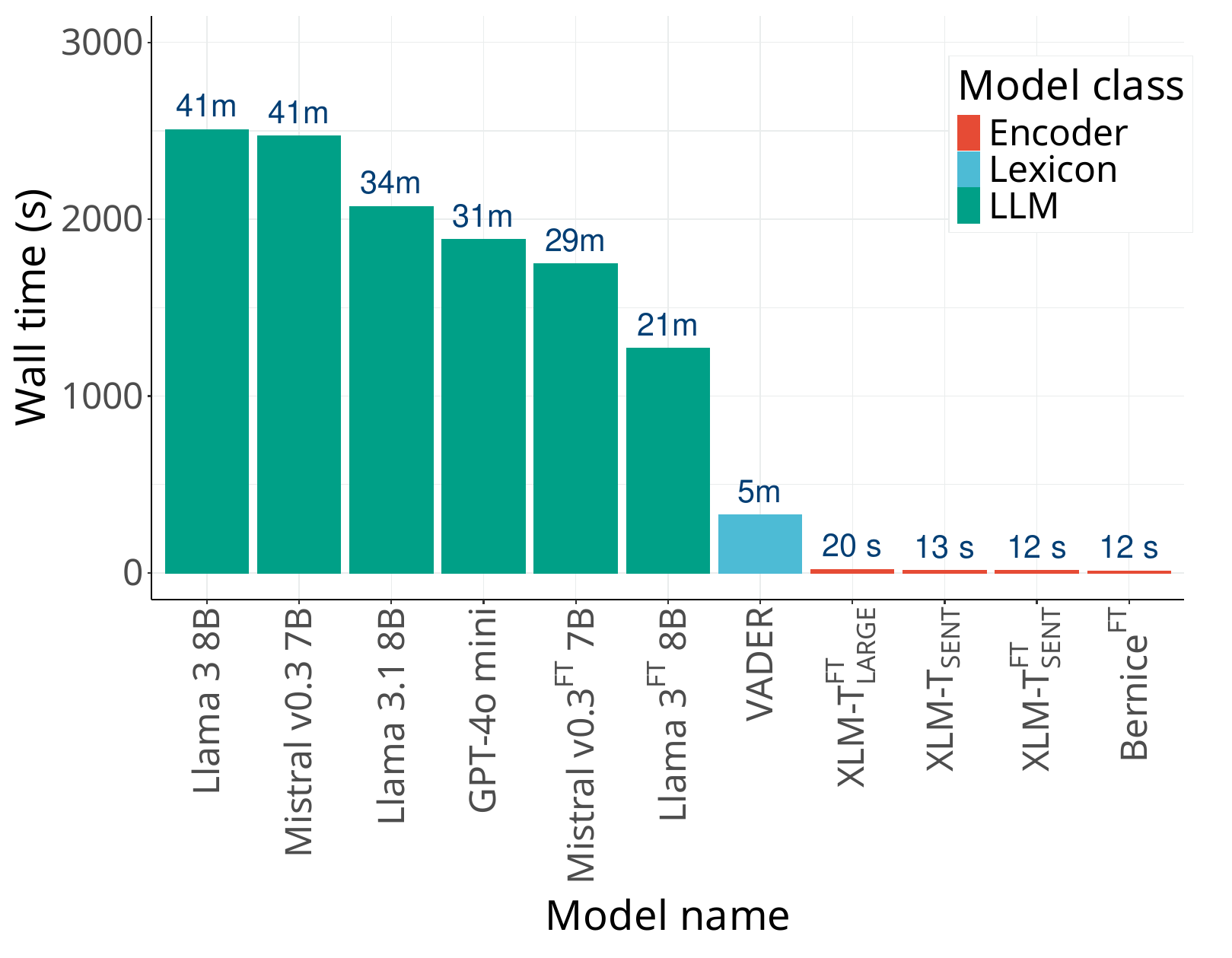}
    \caption{Execution time for each model applied to 2,530 tweets. For LLMs, the time for the prompt that yields the highest F1 score is shown.}
    \label{fig:run_timing}
\end{figure}

The overall model runtimes are shown in Figure \ref{fig:run_timing}. Among the models, LLMs took the longest to run. For GPT-4o mini, which was hosted on OpenAI’s servers, an additional constraint was API rate limiting, which caps the number of requests (and tokens) per minute as well as the level of concurrency; these limits vary by account tier. Throughput can be improved with strategies such as batching inputs and managing concurrency, but the bottleneck cannot be eliminated. Fine-tuned models were generally quicker than their off-the-shelf counterparts due to quantisation. For VADER, translation was included and constitutes almost all of the processing time. Encoder LMs were the fastest overall. For all models, the time required for fine-tuning (detailed in Table \ref{tab:apx_ft_rt}) was excluded. For LLMs, we also excluded the time required to engineer an appropriate prompt, as it was difficult to measure accurately. Nevertheless, this overhead should be considered, as it can increase implementation time.

\textbf{Ease of use} refers to the ease with which a model can be interacted with and deployed, considering the technical knowledge, setup complexity, and infrastructure requirements involved. We found that both encoder LMs and open-source LLMs required similar levels of expertise, particularly for setup and environment configuration. However, open-source LLMs generally required substantially more compute resources unless a quantised version was used. Furthermore, fine-tuning them was considerably more challenging than fine-tuning encoder LMs, requiring both greater technical expertise and longer runtimes. In contrast, VADER and GPT-4o mini did not present these barriers. Because GPT-4o mini is a hosted solution, no model setup was required. This makes it far more accessible for practitioners with limited technical backgrounds. Importantly, this benefit is not inherently tied to being a closed-source model, but rather to being hosted. Nevertheless, some data and prompt preprocessing was still needed before issuing API calls, so using GPT-4o mini was not as simple as typing in a prompt directly into an online interface. We assume that a similar level of expertise is required to prompt GPT-4o mini and use VADER. 

\textbf{Versatility} refers to how easily a model can be adapted to another classification task. For LLMs, adaptation is straightforward, as the user only needs to change the prompt. For encoder models that require fine-tuning, adaptation is also relatively simple, since only the classification head must be updated, although this assumes the availability of domain-specific data. In contrast, the off-the-shelf encoder classification model and the lexicon model used here were developed specifically for sentiment analysis and therefore cannot be readily adapted to other tasks, limiting their versatility.

The \textbf{data required} to use a model closely relate to model versatility. Off-the-shelf models offer the advantage of requiring little to no annotated data, making them appealing for quick deployment. While prompting may require some annotated examples, particularly in few-shot setups, this number is typically small, as demonstrated in our experiments. In contrast, fine-tuning a model necessitates a substantial volume of annotated data. Compiling this data represents a substantial effort. Every time a model needs to be adapted for a new classification task, a new dataset must be collected and annotated.

A crucial consideration related to data is the issue of \textbf{data privacy}. Many applications require that data remain confidential throughout processing. When running models locally, data remains private since all computation is performed within the local environment. By contrast, closed-source hosted models such as GPT-4o mini require user data to be transmitted externally to the provider's servers. This reliance on third-party infrastructure introduces potential privacy concerns, the severity of which depends on how the hosting company stores, processes, and utilises user data. 

The \textbf{cost} to run the models is the final category.
An important consideration for closed-source hosted models is that each API call incurs a usage fee. The optimal dynamic annotation prompt cost 0.24 US dollars (USD) to process 2,530 tweets. Across all prompts, the total cost was 1.39 USD, and the cumulative cost across all runs was 4.27 USD (see Appendix \ref{apx:cgpt_cost}). Open-source LLMs and encoder models, by contrast, can be run locally, although they require access to GPUs. Encoder models are less compute-intensive and can often run on consumer hardware, whereas LLMs typically require larger GPUs. As explained in our discussion of runtime above, we ran these on an in-house server. While this setup carries associated costs (e.g., amortised capital costs, depreciation, and energy), these are difficult to quantify precisely. Consequently, we do not report server costs directly. Instead, for cases where in-house compute is unavailable, crude cost estimates for running encoder LMs and LLMs on cloud resources are provided in Appendix \ref{apx:elm_llm_cost}.

\section{Discussion}
In this paper, we compared three classes of models, LLMs, encoder LMs and a lexicon-based approach, using an annotated dataset of 2,530 tweets across eight languages. The evaluation considered both accuracy and, more broadly, the intention of informing practical recommendations for model selection. For the LLMs, this involved testing a range of prompts that varied in the amount of information provided and the language used, combining country-specific and English formulations.

We found that fine-tuned encoder LMs were the best-performing models. The superior performance of encoder LMs over lexicons was consistent with the literature reviewed. Moreover, we found that most off-the-shelf and fine-tuned LLMs performed comparably to the encoder LMs, although their performance is prompt-dependent.

Across the range of prompt configurations, prompts with more context performed better and the optimal language of instruction changed based on the amount of context provided. Furthermore, dynamic prompts performed best across most models. These results varied between fine-tuned and off-the-shelf LLMs. Across all prompts, responses were similar in length and were easy to parse for classification.

Overall, with two exceptions, the best-performing prompts were dynamic prompts with English instructions. The first was GPT-4o mini, which was expected given its multilingual capabilities. The second was Llama 3, which was unexpected because, unlike its successor Llama 3.1, it officially supports only English. The superior performance of cross-lingual prompts in few-shot settings supports \citeposs{zhu-etal-2024-model} finding that the English-centric LLMs they tested could adapt to the target language with limited data. Moreover, in line with their study, we found that while the closed-source model performed better in zero-shot settings, this advantage diminished when open-source LLMs were exposed to task data through fine-tuning or few-shot prompting.

Our analysis was applied to a manually curated dataset of tweets. Securing expert annotators proved challenging, resulting in a single primary annotator for languages other than English. This made it difficult to disentangle differences in polarity distributions across countries arising from annotator bias versus cultural variation. This limitation reflects a common issue when working across multiple languages in an English-centric environment, and is likely to be even more pronounced for more complex annotation tasks. These challenges highlight that large-scale manual annotation across many languages is rarely feasible in practice, underscoring the need for validated automatic approaches that, once established, can be applied to analyse large volumes of social media data at scale.

Although our annotated sample is relatively small, we argue that its topic diversity may allow for a more balanced reflection of public sentiment across a broader range of pandemic-related issues. We adopted a stratified sampling approach to retain the distribution of search terms from the larger corpus, which public health experts had curated.
In contrast, many existing datasets focus heavily on a narrow subset of topics (for example, lockdowns, masks, or vaccines), which can introduce topic-specific bias. For instance, \citet{Lamsal2022} and \citet{banda2021} used 13 and 14 search terms, respectively, many of which overlapped, illustrating limited topic scope.

The benefits of constructing our dataset extend beyond ensuring topic diversity. The process of curating an annotated dataset is a crucial step when adapting models to new domains, enabling a consistent evaluation framework. Undertaking this process ourselves informed our evaluation of model dimensions beyond accuracy. These dimensions, which informed our recommendation table, are not well documented and are often not considered together in NLP research, despite their importance for real-world applications.

Considering the non-expert user, it is important to reflect on the specific tasks that are most important to them. Our work has focussed on classifying sentiment polarity. However, in conjunction with advancements in NLP, the scope of sentiment analysis has expanded. This trend is evident in the literature, where the range of benchmark tasks has expanded to include, for example, aspect-based sentiment analysis and stance detection \citep{zhang-etal-2024-sentiment, antypas-etal-2023-supertweeteval}. We note that some of these tasks may be more useful in a public health context. For instance, in the case of COVID-19 vaccination, stance and aspect-based sentiment classification could provide more valuable insights than general sentiment polarity, as these methods offer a deeper understanding within a topic-specific context \citep{de2022behavioural}. While the general nature of our task might limit its immediate utility for more specialised downstream applications, our recommendations extend more broadly.

We have provided recommendations, which enable the non-expert user to determine the most appropriate model class for their task; in practice, the choice between model classes involves trade-offs beyond accuracy alone. Encoder LMs were the quickest to run but required additional time for fine-tuning depending on their size. These models also required technical knowledge, compute resources, and annotated data to fine-tune. Off-the-shelf models such as XLM-T$_{\text{SENT}}$ were available, but as shown, they did not always perform well on bespoke datasets. In cases where data are sparse, an LLM can be a better option. Although these models are easier to interact with, they still require technical knowledge to host and, at larger scales (e.g., in the millions), can be prohibitively slow. For users unfamiliar with fine-tuning or hosting LLMs, a hosted model is recommended. However, both cost and data privacy requirements should be carefully considered. While we only evaluated a closed-source hosted LLM, it is important to note that other approaches exist to improve usability. For example, \citet{camacho-collados-etal-2022-tweetnlp} provide a Python API that offers a straightforward way to interact with and fine-tune encoder LMs, including XLM-T used in this work.

A limitation of our recommendations is the scope of models and configurations considered. Within each category, we restricted the scope to a subset of models; for example, we did not include larger open-source LLMs. The same limitation applies to closed-source models, where we could have examined larger variants, reasoning-focussed models, and model families from other providers such as Anthropic's Claude and xAI's Grok. For VADER, we did not tune the English lexicon to the public health domain, analogous to using a pre-trained model without domain-specific fine-tuning. Finally, an additional class of models worth considering would be traditional ML approaches, such as support vector machines (SVMs) with TF-IDF or lexicon-based features. These approaches have also been used in public health applications and may perform better than lexicon-based methods while remaining simpler than encoder LMs and LLMs \citep{braig2023machine}.

\section{Conclusion}
In this paper, we present a case study that recreates a setting a non-expert user might encounter, particularly when analysing social media data. In our experiments, fine-tuned encoder LMs proved the most accurate, narrowly outperforming LLMs and substantially outperforming a lexicon-based approach. However, given their balance between performance and ease of use, LLMs hold promise in interdisciplinary contexts. To improve the performance of LLMs, further research is needed into optimal prompting strategies, particularly in multilingual settings.

To support non-expert users in selecting a suitable approach, we provide recommendations informed by both qualitative insights and quantitative results. Although our experiments focussed on sentiment polarity, the guidance is broadly applicable to similar classification tasks. Our findings encourage the adoption of more accurate transformer-based techniques over simpler approaches, and our recommendations offer a foundation to facilitate this transition.

\section*{Ethical Statement}
The datasets used in this work were collected using the Twitter API, in full compliance with its terms of service agreement, which continues to apply. We ensured that the privacy of Twitter users was preserved by anonymising all non-verified user mentions and removing potentially identifying URLs. Annotators were shown this anonymised version of the dataset. Given that some tweets were offensive, we included a warning in the annotator guidelines to inform users of the potential content they might encounter. Fair payment was given to the student annotator, while the remaining annotators willingly assisted and are acknowledged below. For reproducibility and transparency, we publicly release all code and data (correctly anonymised and in full compliance with applicable terms of service agreements).

\section*{Acknowledgements}
Tristan Naidoo and Neil Ferguson acknowledge funding from Community Jameel. Jose Camacho-Collados was supported by a UKRI Future Leaders Fellowship. 

We would like to thank Anna Vicco, Anne Cori, Chloe Meehan, Christian Morgenstern, Emma Kern, Iwona Hawryluk, Katharina Hauck, Mara Kont, Nieves Derqui, Nina White, Paula Christen, Rhys Earl, Sabine van Elsland, and Sara Valente de Almeida for translating search terms and annotating tweets. Your time and help were greatly appreciated.

\bibliography{mybib}

\appendix

\section{Search terms}
\label{apx:search_terms}
Initially, we elicited 92 search terms from an expert with knowledge of the progression and policy implemented over the COVID-19 pandemic in the UK. We then translated these terms into the official language of each of the other countries by native speakers who are also considered subject matter experts. The translators only translated those terms they thought were relevant to their country, and also added additional terms. In addition, we used ChatGPT (GPT-3.5, with a knowledge cut-off of September 2021) to augment the search term list \cite{openai-gpt3.5}. In most cases, the suggested terms were already in our search list. The prompt used is given in Appendix \ref{apx:st_aug_prompt}. Given that the underlying large language model (LLM) was trained on a wide array of publicly available data, using it in this context can be considered analogous to searching a semantic database.

Tweets were sampled in proportion to search-term volume within each country. For English, we sampled 0.025\% of tweets per search term (463 tweets). For the remaining languages, due to annotator time constraints, we fixed the sample size at 300 tweets per language, again sampling in proportion to search-term volume. As a result of the small sample sizes, not all search terms are represented in our annotated dataset. The search term associated with each tweet is recorded in the complete dataset, available at \url{https://github.com/tristan-myles/sentiment-analysis-recommendations/tree/main/dataset}. To illustrate the search terms used, the English terms for the UK that appear in our annotated dataset are listed in Table \ref{tab:search_terms}.

\begin{table}[!ht]
\centering
\small
\begin{tabular}{|l|l|l|}
\hline
\multicolumn{3}{|c|}{Search term}\\
\hline\hline
nhs & screening & test and trace \\
covid & ppe & shielding \\
furlough & astrazeneca & tier 2 \\
pcr & quarantine & essential workers \\
vaccine & roadmap & herd immunity \\
lockdown & vaccine passport & track and trace \\
lft & corona & self-isolation \\
mask & social distancing & ventilator \\
covid-19 & tier 4 & isolation \\
coronavirus & work from home & omicron \\
lateral flow & stay alert &  \\
pfizer & tier 3 &  \\
\hline
\end{tabular}
\caption{Search terms included in the annotated dataset for the United Kingdom.}
\label{tab:search_terms}
\end{table}

\section{Annotation}
\label{apx:annot}
\subsection{Annotator details}
There were 12 annotators in total. Ten formed the core annotation group, and two provided additional annotations to obtain agreement statistics for German and French. The demographics of the annotators were as follows: 92\% female, 92\% white and 8\% were of mixed race. For English annotators, the annotators had diverse backgrounds: one England National Health Service worker, one student, and one department of public health postgraduate. The remaining annotators were all either department of public health postgraduates or staff members and were considered to have expert knowledge of the countries whose tweets they annotated. All annotators were native speakers of the language they annotated.

\subsection{Guidelines}
In the guidelines below, \texttt{\{\{COUNTRY\}\}} was replaced with one of: France, Germany, Italy, The Netherlands, Poland, Portugal, Spain, or The United Kingdom

\label{apx:annot_guide}
\subsection*{Sentiment}
You are given \texttt{\{\{N\}\}} tweets, posted by users who have geotagged their location as \texttt{\{\{COUNTRY\}\}}. You are asked to annotate each tweet based on its sentiment and emotion - you can find more details for each of the tasks below.

\paragraph{Warning:} The sample of tweets to annotate may contain sensitive content such as offensive words or swear words.

You are asked to annotate each one based on its sentiment, with three potential category-label pairs:

\begin{table}[!ht]
\centering
      \begin{tabular}{|l|l|}
        \hline
        Category & Label\\
        \hline
        \hline
       Negative & -1 \\ 
       Neutral & 0 \\
       Positive & 1 \\
        \hline
      \end{tabular}
\end{table}

For each tweet, you should assign the single label that best categorises the text; for example, In cases where a tweet conveys both positive and negative sentiments, the annotation should be done based on the predominant sentiment. You should try to annotate all tweets in the sample, even in the cases with limited context or hard to decide. 

Detailed description for each class
\begin{itemize}
    \item Negative (-1):  tweets which attack a person, group, product or policy, express disgust or unhappiness towards something, or criticize something.
    \item Positive (1): tweets which express happiness, praise a person, group, country or product, or applaud something.
    \item Neutral (0): tweets that state facts, give news or are advertisements. In general, those which don't fall into the above 2 categories.
\end{itemize}

\subsection*{Extra information}
There are three additional pieces of information that should be captured:
\begin{enumerate}
    \item Is the tweet easy to annotate? A single column is provided for both sentiment and emotion. Difficulty in annotation includes both cases where there is not enough context to provide an annotation or where it is difficult to determine the appropriate category. 
    \item Does a tweet relate to the \texttt{\{\{COUNTRY\}\}} or not.
    \item Does a tweet relate to the COVID-19 pandemic or not.
\end{enumerate}

The labels and column names related to each are provided below.

1. Column: Hard-to-annotate
\begin{table}[!ht]
  \centering
      \begin{tabular}{|l|l|}
        \hline
        Category & Label \\
        \hline
        \hline
       Hard to annotate & 1 \\ 
       Easy to annotate & Leave blank \\
        \hline
      \end{tabular}
  
\end{table}
\newpage
2. Column: \texttt{\{\{COUNTRY\}\}}-related
\begin{table}[!ht]
  \centering
      \begin{tabular}{|l|l|}
        \hline
        Category & Label  \\
        \hline
        \hline
        Not \texttt{\{\{COUNTRY\}\}} related & -1 \\
        \texttt{\{\{COUNTRY\}\}} related & 1\\
        Not sure & Leave blank \\
        \hline
      \end{tabular}
  
\end{table}

3. Column: COVID-related
\begin{table}[!ht]
  \centering
      \begin{tabular}{|l|l|}
        \hline
        Category & Label \\
        \hline
        \hline
        Not COVID related & -1 \\
        COVID related & 1\\
        Not sure & 0 \\
        \hline
      \end{tabular}
  
\end{table}

\textbf{Notes:}
\begin{itemize}
    \item The labelling should be done only by the information available in the text, i.e. do not follow links present in a tweet.
    \item In cases where a tweet only includes news titles, try to assess the sentiment of the shared news. 
    \item If a tweet does not relate to COVID, do not label sentiment, but still do label whether it is related to \texttt{\{\{COUNTRY\}\}} or not. 
\end{itemize}

\section{Prompts}
\label{apx:prompts} 
\subsection{Augment prompt} 
\label{apx:st_aug_prompt}

\begin{small}
\begin{Verbatim}
What were the 30 most commonly used public 
policy terms specific to {{COUNTRY}} used
during the COVID-19 pandemic?
\end{Verbatim}
\end{small}

Where \texttt{\{\{COUNTRY\}\}} was replaced with one of: France, Germany, Italy, The Netherlands, Poland, Portugal, Spain, or The United Kingdom

\subsection{Sentiment analysis prompts} 
\label{apx:sent_prompts} 
This section includes the prompts in English only. The prompts for the other countries are identical in content and differ only in language and in the replacement of \texttt{\{\{COUNTRY\}\}} in the annotation prompt with the relevant country (France, Germany, Italy, the Netherlands, Poland, Portugal, Spain, or the United Kingdom). The full set of prompts in all languages is available at \url{https://github.com/tristan-myles/sentiment-analysis-recommendations/blob/main/python/src/prompting/prompts.yml}.

For prompts with examples, the example tweet used in the static configuration is marked (static), and the one used in the dynamic configuration is marked (dynamic). In the dynamic configuration, \texttt{\{\{NEG\_TWEET\}\}}, \texttt{\{\{NEU\_TWEET\}\}}, and \texttt{\{\{POS\_TWEET\}\}} are replaced by country-specific tweets.

\subsubsection{Zero-shot}
\begin{small}
\begin{Verbatim}
You're given a tweet about COVID-19.
Classify it to one of the following
categories: NEGATIVE, NEUTRAL, or POSITIVE.

Provide only a single word, the relevant
category, as your response. 
\end{Verbatim}
\end{small}

\subsubsection{Few-shot}
\begin{small}
\begin{Verbatim}
You're given a tweet about COVID-19.
Classify it to one of the following 
categories: NEGATIVE, NEUTRAL, or POSITIVE.

Provide only a single word, the relevant
category, as your response. 

###
Example 1:
(static)
Tweet: Well what a very shitty day and 
       a waste of a bank holiday...

       I would honestly rather have gone to
       work!! Damn you rain and lockdown

(dynamic)
Tweet: {{NEG_TWEET}}

Label: NEGATIVE

###
Example 2:
(static)
Tweet: @crawleytown is a lateral flow test 
       needed for tonight’s game?

(dynamic)
Tweet: {{NEU_TWEET}}

Label: NEUTRAL

###
Example 3:
(static)
Tweet: So happy to see the sun shining again
       today!!! 

       Social distancing street party gig 
       goes ahead in St Helens this 
       afternoon!!!

       Happy Saturday peeps

(dynamic)
Tweet: {{POS_TWEET}}

Label: POSITIVE
\end{Verbatim}
\end{small}

\subsubsection{Annotation}
\begin{small}
\begin{Verbatim}
You are given a tweet, posted by users who
have geo-tagged their location as the
{{COUNTRY}}.

You are asked to annotate the tweet based 
on its sentiment into one of three 
categories: NEGATIVE, NEUTRAL, or POSITIVE.

Provide only a single word, the relevant
category, as your response.

Detailed descriptions are given for each 
class below:
NEGATIVE: tweets which attack a person,
          group, product or policy, express 
          disgust or unhappiness towards 
          something, or criticize something.
POSITIVE: tweets which express happiness, 
          praise a person, group, country 
          or product, or applaud something.
NEUTRAL : tweets that state facts,  give 
          news or are advertisements. In 
          general, those which don’t fall 
          into the above 2 categories.

For each tweet, you should assign the 
single label that best categorises the text; 
for example, In cases where a tweet conveys
both positive and negative sentiments, the 
annotation should be done based on the 
predominant sentiment. You should try to 
annotate all tweets in the sample, even in 
the cases with limited context or hard 
to decide.

Here are some additional notes for when 
you label the tweet:
- The labeling should be done only by the
information available in the text, i.e. do
not follow links present in a tweet.
- In cases where a tweet only includes news 
titles, try to assess the sentiment of the 
shared news title
- All urls have been removed and have been
replaced by http
- Only the handles of verified users are 
shown, all other users are anonymised and  
their handle is replaced with @user

###
Example 1:
(static)
Tweet: Well what a very shitty day and 
       a waste of a bank holiday...

       I would honestly rather have gone to
       work!! Damn you rain and lockdown

(dynamic)
Tweet: {{NEG_TWEET}}

Label: NEGATIVE

###
Example 2:
(static)
Tweet: @crawleytown is a lateral flow test
       needed for tonight’s game?

(dynamic)
Tweet: {{NEU_TWEET}}

Label: NEUTRAL

###
Example 3:
(static)
Tweet: So happy to see the sun shining again
       today!!! 

       Social distancing street party gig
       goes ahead in St Helens this
       afternoon!!!

       Happy Saturday peeps

(dynamic)
Tweet: {{POS_TWEET}}

Label: POSITIVE
\end{Verbatim} 
\end{small}

\section{Prompt run configuration}
\label{apx:run_config}
\begin{table}[!ht]
    \centering
    \begin{tabular}{|l|r|r|r|}
    \hline
    Prompt & Runs & Folds & Dataset size per run\\
    \hline
    \hline
    Zero-shot & 5 & - & 2530 \\
    Few-shot (static) & 5 & - & 2530\\
    Few-shot (dynamic) & 1 & 5 &506$^*$\\
    Annotation (static) & 5 & - & 2530\\
    Annotation (dynamic) & 1 & 5 & 506$^*$\\
    \hline
\end{tabular}
\caption[Run configuration across the different prompting configurations]{Run configuration across the different prompting configurations. $^*$indicates that a different set of tweets is used per fold.}
\label{apx:tab_run_config}
\end{table}

\section{Hyperparameter tuning}
\label{apx:hp_tuning}
This section reports the hyperparameter search spaces and per-fold optimal configurations for the encoder LM and LLM hyperparameter tuning procedures described in Section \ref{sec:meth} of the main text.

\textbf{Encoder LM tuning details}
For each of the five folds, 15 trials were conducted across the search space given in Table \ref{tab:apx_ss_encoder}. The per-fold optimal configurations are reported in Table \ref{tab:hp_res_encoder}.

\begin{table}[!ht]
    \centering
    \begin{tabular}{|l|l|}
        \hline
        Parameter & Values  \\
        \hline
        \hline
        Learning rate & $\log\mathcal{U}(10^{-6}, 10^{-3})$\\
        Batch size & $[2, 4, 8, 16, 32, 64]$ \\
        Epochs & [1;15) \\
        \hline
        Random seed & 3141\\
        \hline
    \end{tabular}
    \caption{Hyperparameter search space for encoder models}
    \label{tab:apx_ss_encoder}
\end{table}

\tablefirsthead{%
    \hline
    Model & Fold & LR & Batch & Epochs \\
    \hline
    \hline}
\tablehead{%
    \hline
    Model & Fold & LR & Batch & Epochs \\
    \hline
    \hline}
\tabletail{%
    \hline
    \multicolumn{5}{|r|}{\small\sl continued on next column}\\
    \hline}
\tablelasttail{\hline}
\bottomcaption{The best hyperparameter tuning configuration per encoder language model per fold. LR refers to the learning rate.}
\label{tab:hp_res_encoder}
\begin{center}
\begin{supertabular}{|c|r|r|r|r|}
     & 0 & 5.1e-5 & 16 & 11 \\
     & 1 & 6.1e-6 & 8 & 6 \\
    Bernice & 2 & 1.4e-4 & 64 & 3 \\
     & 3 & 6.1e-6 & 8 & 6 \\
     & 4 & 5.1e-5 & 16 & 11 \\
    \hline
     & 0 & 1.8e-5 & 2 & 4 \\
     & 1 & 6.1e-6 & 8 & 6 \\
    XLM-T$_{\text{SENT}}$ & 2 & 1.4e-4 & 64 & 3 \\
     & 3 & 5.1e-5 & 16 & 11 \\
     & 4 & 9.3e-5 & 64 & 7 \\
    \hline
     & 0 & 1.9e-6 & 8 & 7 \\
     & 1 & 1.8e-5 & 8 & 10 \\
    XLM-T$_{\text{LARGE}}$ & 2 & 1.9e-6 & 8 & 7 \\
     & 3 & 1.8e-5 & 8 & 10 \\
     & 4 & 1.8e-5 & 8 & 10 \\
\end{supertabular}
\end{center}

\textbf{LLM tuning details}
For each of the five folds, five trials were conducted across the search space in Table \ref{tab:apx_ss_llm}, fewer than for encoder LMs given the higher computational cost. The per-fold optimal configurations are reported in Table \ref{tab:hp_res_llms}.

The \texttt{bitsandbytes} quantisation configuration used:
\begin{itemize}
    \item \texttt{load\_in\_4bit=True}
    \item \texttt{bnb\_4bit\_quant\_type="nf4"}
    \item \texttt{bnb\_4bit\_compute\_dtype=torch.bfloat16}
    \item \texttt{bnb\_4bit\_use\_double\_quant=True}
\end{itemize}
\vspace{5pt}

\begin{table}[!ht]
    \centering
    \begin{tabular}{|l|l|}
        \hline
        Parameter & Values \\
        \hline
        \hline
        Learning rate & $\mathcal{U}(10^{-9}, 10^{-5})$\\
        Batch size & $[2, 4, 8]$ \\
        Epochs & [5;15) \\
        LoRA Dropout & [0.0, 0.05, 0.1] \\
        LoRA Alpha & [8, 16, 32, 64, 128, 256] \\
        LoRA R & [8, 16, 32, 64, 128, 256] \\
        Temperature & $\mathcal{U}(0,1)$ \\
        \hline
        Random seed & 3141\\
        \hline
    \end{tabular}
    \caption{Hyperparameter search space for large language models}
    \label{tab:apx_ss_llm}
\end{table}

\begin{table}[H]
    \centering
    \small
    \setlength{\tabcolsep}{2pt}
    \begin{tabular}{|l|r|r|r|r|r|r|r|r|}
        \hline
        Model & Fold & LR (e-6) & Batch & Ep & Temp & Drop & $\alpha$ & $r$ \\
        \hline
        \hline
         \multirow{5}{*}{Llama 3 8B}  & 0 & 9.5 & 2 & 8 & 0.53 & 0 & 256 & 32\\
          & 1 & 7.1 & 4 & 8 & 0.61 & 0 & 32 & 256\\
          & 2 & 2.2 & 4 & 6 & 0.61 & 0.1 & 256 & 128\\
          & 3 & 5.0 & 4 & 9 & 0.41 & 0 & 256 & 128\\
          & 4 & 3.3 & 2 & 9 & 0.97 & 0.1 & 16 & 64\\
          \hline
        \multirow{5}{*}{Mistral v0.3 7B} & 0 & 5.2 & 2 & 10 & 0.47 & 0 & 8 & 16\\
          & 1 & 4.0 & 2 & 9 & 0.78 & 0.05 & 128 & 64\\
          & 2 & 5.6 & 2 & 12 & 0.16 & 0.05 & 256 & 128\\
          & 3 & 7.1 & 2 & 8 & 0.65 & 0.1 & 64 & 64\\
          & 4 & 3.8 & 8 & 6 & 0.16 & 0.1 & 256 & 8\\
        \hline
    \end{tabular}
    \caption{The best hyperparameter tuning configuration for each LLM per fold. Drop (dropout), $\alpha$, and $r$ are LoRA hyperparameters. LR refers to the learning rate, Ep refers to epochs, and Temp refers to the LLM temperature.}
    \label{tab:hp_res_llms}
\end{table}

\textbf{Runtime}
\tablefirsthead{%
    \hline
    Model & Wall time & N trials \\
    \hline
    \hline}
\tablehead{%
    \hline
    Model & Wall time & N trials \\
    \hline
    \hline}
\tabletail{%
    \hline
    \multicolumn{3}{|r|}{\small\sl continued on next column}\\
    \hline}
\tablelasttail{\hline}
\bottomcaption{The total wall time in hours, minutes, and seconds to fine-tune each model. N trials refers to the number of hyperparameter trials run.}
\label{tab:apx_ft_rt}
\begin{center}
\begin{supertabular}{|l|r|r|}
    XLM-T$_{\text{SENT}}$ & 4h 58m 11s & 75\\
    Bernice & 6h 44m 10s & 75\\
    XLM-T$_{\text{LARGE}}$ & 21h 16m 58s & 75\\
    Llama 3 8B & 43h 21m 38s & 25\\
    Mistral v0.3 7B &  49h 28m 28s & 25 \\
\end{supertabular}
\end{center}
 

\section{Evaluation metrics}
\label{apx:evaluation metrics}
We evaluated model performance using accuracy, precision, recall, the F1 score, and the proportion of crossover misclassifications between negative and positive classes. Each metric is defined below. 

For a given class $c$ (negative, neutral, or positive), precision, recall, and the F1 score are defined as follows:\begin{align*}
    \text{Precision}_c &= \frac{TP_c}{TP_c + FP_c}, \\
\text{Recall}_c &= \frac{TP_c}{TP_c + FN_c}, \\ 
F1_c &= \frac{TP_c}{TP_c + \tfrac{1}{2}(FP_c + FN_c)}
\end{align*}
where $TP_c$ (true positives) is the number of tweets correctly predicted as class $c$, $FP_c$ (false positives) is the number of tweets incorrectly predicted as class $c$, and $FN_c$ (false negatives) is the number of tweets from class $c$ incorrectly predicted as another class. Across these metrics, we report macro-averages, calculated as the unweighted mean across the negative, neutral, and positive classes. By contrast, micro-averages weight classes by frequency and are dominated by the majority class, making them less suitable for our imbalanced dataset (see Table \ref{tab:annot_dataset}).

Using the notation above, and with 
$N$ denoting the total number of tweets and 
$neg$, $neu$, and 
$pos$ representing the negative, neutral, and positive classes respectively, accuracy is defined as:
\begin{align*}
\text{Accuracy} = \frac{TP_{neg}+TP_{neu}+TP_{pos}}{N}
\end{align*}
In addition, we reported the proportion of crossover misclassification between negative and positive classes. We denote the number of positive tweets misclassified as negative as  $FN_{pos \rightarrow neg}$ and the number of negative tweets misclassified as positive as $FN_{neg \rightarrow pos}$. We used the entire sample as the denominator to enable comparisons across models. Based on this, the crossover is defined as:
\begin{align*}
\text{Crossover} = \frac{FN_{pos \rightarrow neg} + FN_{neg \rightarrow pos}}{N}
\end{align*}

\section{Cost estimate}
\subsection{Encoder LMs and LLMs}
\label{apx:elm_llm_cost}
Assuming compute is unavailable, we provide an estimate of running our experiments using cloud computing services. We emphasise that this is a crude estimate.  

To obtain a cost estimate of running each model used in our experiment, we started by using the \texttt{Hugging Face model-memory-usage space} tool to obtain the memory requirement for each model \cite{hf2025memory}. We inflated this by 20\% to allow for additional overheads during inference, taking the ceiling to the nearest first decimal as the result. For Mistral v0.3 7B we obtained the GPU requirement from \citeposs{mistral2025weights} official guide rather than using the Hugging Face tool.

Based on the memory requirement we found an appropriate GPU instance on Amazon Web Services. We identified the following instances and their associated costs  \cite{aws2025pricing}. We used on-demand costing which we acknowledge may not be the most efficient. Moreover, we acknowledge that there may be cheaper providers, especially in cases where the virtual machine can be customised.

\begin{itemize}
    \item \texttt{g6e.xlarge}: 4 vCPUs (AMD EPYC 7R13), 32 GB (DDR4) 1 GPU with 48GB VRAM (NVIDIA L40S Tensor Core GPUs). The cost per hour is 1.861 USD. We use this instance to cost inference for Llama 3 and Llama 3.1, and fine-tuning for both LLMs (Llama 3 and Mistral v0.3), given the additional memory required during training.
    \item \texttt{g4dn.xlarge}: 4 vCPUs (Intel Cascade Lake P-8259C), 16 GB (DDR4) 1 GPU with 16GB VRAM (NVIDIA T4 Tensor Core). The cost per hour is 0.526 USD. We use this instance to cost inference for Mistral v0.3, and both inference and fine-tuning for the encoder LMs. 
\end{itemize}

Using the above costs, we multiplied them by the wall times in our experiments. We did not estimate inference costs for the fine-tuned LLMs, because these are difficult to calculate since memory requirements depend on the quantisation strategy. The results of applying this process are given in Table \ref{apx:tab_elm_llm_cost}.

\begin{table}[!ht]
\centering
\begin{tabular}{|l|r|l|r|r|r|}
  \hline
Model name & VRAM (GB)  & I cost & T cost & FT cost\\ 
  \hline
  \hline
  Llama 3.1 & 34 & 1.07 & 8.55 & - \\ 
  Llama 3 & 34 & 1.30 & 8.25 & 80.69 \\ 
  Mistral v0.3 & 16 & 0.36 & 2.86 & 92.07 \\ 
  XLM-T$_{\text{LARGE}}$ & 2.5 & 0.003 & 0.003 & 11.19 \\ 
  Bernice & 1.3 & 0.002 & 0.002 & 3.54 \\ 
  XLM-T$_{\text{SENT}}$ & 1.3 & 0.002 & 0.002 & 2.61 \\ 
   \hline
\end{tabular}
\caption{The cost (USD) of running each model using AWS compute. \texttt{I cost} is the inference cost, for LLMs this is the cost for the best-performing prompt. \texttt{T cost} is the total cumulative cost across all tweets and runs and \texttt{FT cost} is the cost to fine-tune the model.  The cost is given in USD for all columns. VRAM requirements assume a batch size of 1.}
\label{apx:tab_elm_llm_cost}
\end{table}

\subsection{GPT-4o mini}
\label{apx:cgpt_cost}
We assumed the following cost rates per one million tokens, as specified by OpenAI's pricing structure: input=0.15 USD and output=0.60 USD \cite{openai2025pricing}. These estimates assume no caching; cached input tokens are billed at half the standard rate (0.075 USD per million tokens). However, OpenAI does not indicate whether an input has been cached, and as experiments were conducted using a shared account, we were unable to determine the exact cost. Table \ref{apx:tab_cost} reports the cost per prompt for a single pass over 2,530 tweets, averaged across runs where applicable. Accounting for the number of runs per prompt (Table \ref{apx:tab_run_config}), the cumulative cost was 4.27 USD. Given the repeated use of prompts, it is likely that inputs were cached, so these estimates should be considered upper bounds.

\begin{table}[ht]
\centering
\small
\setlength{\tabcolsep}{3pt}
\begin{tabular}{|l|r|r|r|}
    \hline
    Prompt  & Input & Output & Cost \\ 
    \hline
    \hline
    Zero-shot  & 302 447 & 10 518 & 0.05 \\ 
    Zero-shot [en] & 291 347 & 8 458 & 0.05 \\
    \hline
    Few-shot (static)  & 660 647 & 10 576 & 0.11 \\ 
    Few-shot (static)[en] & 594 947 & 8 765 & 0.09 \\ 
    Few-shot (dynamic)  & 754 025 & 10 488 & 0.12 \\ 
    Few-shot (dynamic)[en]  & 709 325 & 8 559 & 0.11 \\ 
    \hline
    Annotation (static) & 1 473 367 & 10 543 & 0.23 \\
    Annotation (static)[en]  & 1 233 667 & 8 933 & 0.19 \\
    Annotation (dynamic) & 1 534 985 & 10 475 & 0.24 \\ 
    Annotation (dynamic)[en]  & 1 347 185 & 8 748 & 0.21 \\ 
    \hline
    \textit{Total} & \textit{8 901 942} & \textit{96 062} & \textit{1.39} \\ 
    \hline
\end{tabular}
\caption{Average cost per prompt across 2,530 tweets. Units: Input and Output: tokens, and Cost: USD. Totals are computed before rounding, so rows may not sum exactly to the total.}
\label{apx:tab_cost}
\end{table}

\section{Code}
All code and data needed to reproduce the results in this paper are available at
\url{https://github.com/tristan-myles/sentiment-analysis-recommendations}.
The repository has three components:

\begin{itemize}
  \item \texttt{dataset/}: the annotated dataset of 2,530 tweets across eight
        languages. In line with Twitter's terms of service, the tweet text is not
        shared, but it can be recovered by rehydrating the shared tweet IDs
        via the Twitter API.
  \item \texttt{python/}: data preparation (majority-vote aggregation of the UK
        annotations, inter-annotator agreement, and the five-fold
        cross-validation split) and the model runs for all three model classes:
        VADER, encoder LMs (off-the-shelf and fine-tuned), and LLMs (prompting
        with all prompt variants, and QLoRA fine-tuning). 
  \item \texttt{R/}: an \texttt{orderly} project that processes the model
        outputs into tables, figures, and reported numbers in the paper.
        Each report maps to a part of the paper: \texttt{data\_section}
        (Tables 1 and 6), \texttt{RQ1} (Tables 3 and 18-21; Figure 1),
        \texttt{RQ2} (Table 4; Figures 2 and 4), and \texttt{RQ3}
        (Tables 13 and 14; Figures 3, 5, and 6).
\end{itemize}

The model outputs from our runs are included, so all results can be reproduced
from the R project alone, without a GPU or API access. Re-running the models
requires rehydrated tweets, a GPU for the encoder LMs and open-source LLMs, and
an OpenAI API key for GPT-4o mini. Package versions are pinned in \texttt{requirements.txt} (Python 3.12) and \texttt{renv.lock} (R 4.6, orderly 2.0.3). Each component's README gives setup instructions.

\onecolumn
\section{Model details}
\label{apx:mod_dets}
\begin{table}[!ht]
\centering
\begin{tabular}{|l|l|r|}
  \hline
  Model name & Lang support & Num params  \\ 
  \hline
  \hline
  Llama 3.1  & 8 & 8 701 349 888 \\ 
  Llama 3 & English & 8 597 540 864  \\ 
  Mistral v0.3 & Unspecified & 7 403 212 800 \\ 
   XLM-T$_{\text{LARGE}}$ & 30 $\vert$ 100 & 559 893 507 \\
  Bernice & 66 & 277 749 507 \\ 
  XLM-T$_{\text{SENT}}$ &  8  $\vert$ 30 $\vert$ 100 & 278 045 955  \\ 
  GPT-4o mini & 50+ & - \\

  VADER & English & - \\ 
   \hline
\end{tabular}
\caption{Details of the models used. Columns: Lang support: language support, and Num params: the number of parameters per model. For XLM-T$_{\text{LARGE}}$, the first number refers to the language support based on fine-tuning, while the second number refers to the number of languages supported by the base model. For XLM-T$_{\text{SENT}}$, the first number refers to the number of languages the classification head was trained on and the other two numbers are the same as for XLM-T$_{\text{LARGE}}$.
OpenAI states GPT-4o mini supports more than 50 languages but an exact figure is not provided. For both Llama models, we report the officially supported languages, although the model releases state that the models were also trained on a small sample of additional languages.}
\label{tab:model_size}
\end{table}

\begin{table}[!ht]
\centering
\resizebox{\linewidth}{!}{
\begin{tabular}{|l|l|p{8cm}|}
  \hline
Model name & Link & Citation \\ 
  \hline
  \hline
  Llama 3.1  &\texttt{https://huggingface.co/meta-llama/Llama-3.1-8B-Instruct} & \multirow{2}{*}{\cite{grattafiori2024llama3herdmodels}}\\ 
  Llama 3 &\texttt{https://huggingface.co/meta-llama/Meta-Llama-3-8B-Instruct} & \\ 
  Mistral v0.3 & \texttt{https://huggingface.co/mistralai/Mistral-7B-Instruct-v0.3} & \cite{jiang2023mistral7b}\\ 
   \multirow{2}{*}{XLM-T$_{\text{LARGE}}$}  & \multirow{2}{*}{\texttt{https://huggingface.co/cardiffnlp/twitter-xlm-roberta-large-2022}} & \cite{barbieri-etal-2022-xlm, loureiro-etal-2022-timelms}\\
  Bernice &\texttt{https://huggingface.co/jhu-clsp/bernice} & \cite{delucia-etal-2022-bernice}\\ 
  XLM-T$_{\text{SENT}}$ & \texttt{https://huggingface.co/cardiffnlp/twitter-xlm-roberta-base-sentiment} & \cite{barbieri-etal-2022-xlm}  \\ 
  GPT-4o mini & \texttt{https://platform.openai.com/docs/models/gpt-4o-mini} & \cite{brown2020languagemodelsfewshotlearners}\\
  VADER (English) & \texttt{https://github.com/cjhutto/vaderSentiment} & \cite{hutto2014vader}\\ 
  VADER (French) & \texttt{https://github.com/thomas7lieues/vader\_FR} & -\\ 
  VADER (German) & \texttt{https://github.com/KarstenAMF/GerVADER} & \cite{tymann2019gervader}\\ 
  VADER (Italian) & \texttt{https://github.com/AndreaRussoAgid/VADER-Italian-Sentiment} & \cite{martinis2022}\\ 
  VADER (Portuguese) & \texttt{https://github.com/rafjaa/LeIA} & -\\ 
   \hline
\end{tabular}}
\caption{Links and citations of the models used.}
\label{tab:model_details}
\end{table}

\section{Prompts per fold}
\label{apx:prompts_per_fold}
The tweets that replace \texttt{\{\{NEG\_TWEET\}\}}, \texttt{\{\{NEU\_TWEET\}\}}, and \texttt{\{\{POS\_TWEET\}\}} in the United Kingdom dynamic prompts are given in Table \ref{tab:fold_tweets_uk}. The tweets used for the remaining countries can be found at \url{https://github.com/tristan-myles/sentiment-analysis-recommendations/blob/main/python/src/prompting/tweets_per_fold.json}.

\begin{longtable}{| p{0.05\linewidth}| p{0.3\linewidth} | p{0.3\linewidth}| p{0.3\linewidth}|}

    \hline
       Fold & Negative & Neutral & Positive \\
    \hline 
    \hline 
\endfirsthead

    \hline
      Fold & Negative & Neutral & Positive \\
    \hline
    \hline 
\endhead

\hline
\multicolumn{4}{|r|}{\textit{Continued on next page}} \\
\hline
\endfoot
\endlastfoot  
        0 & From Monday you can fly to twelve countries with no quarantine requirements on return but you can’t sit inside a pub socially distanced in Glasgow. Nice one. & Station 19 star Danielle Savre donates eggs to help gay best friend have baby via surrogate: U.K. · Latest headlines Lilibet Diana Mountbatten-Windsor World News You Mag Event Books Mail Shop Property Horoscopes Blogs Motoring Covid-19. http & Anyone struggling with lockdown so far....honestly go out and get a walk in....does the world of good. I've been out everyday after I finish my work, and it helps massively. \\
        \hline
        1 & I felt as if I live in a parallel universe this evening, watching the UK daily briefing. I knew about loss of sense of taste and smell months ago. \#Coronavirus & ``Face mask in ``Seeing In The Dark''. Reusable, washable, pleated,..." in \#Rugby \#UnitedKingdom http & 2017! Forgot about this \#BlackInTheUnionJack great to have seen the documentary again recently pre lockdown http \\
        \hline
        2 & Why? When you have an underlying health problem, why would the relief of getting the vaccine not make you feel better? http & Anyone here is planning to jump to the digital nomadism lifestyle when all this covid situation is over? \#digitalnomad & http Ed Sheeran has reportedly donated over £1 million to charities in his local area - \#COVID19Pandemic \#ThankYouNHS \#coronavirus \#covid19 \#EdSheeranMusic @edsheeran \#EdSheeran http http \\
        \hline
        3 & \twemoji{1f637}  Hard of hearing Tory Tim Montgomerie's not so casual, on message tweet regarding Sadiq Khan's choice to wear a mask has bred some strange responses, including the use of the impersonal pronoun for objects and very small animals. Disclaimer: Other mask wearers are available \twemoji{1f637}  http & A strong article from @SundayTimesZA terrible affect on death numbers http \#delayinlockdownbyUkGovt @BorisJohnson @UKLabour @user &  It's the little things that matter... Just handed a seafarer a tube of toothpaste. He had tears in his eyes as he thanked me and said that he had been praying for someone to come and help him today.  \twemoji{1f64f} \#seafarers \#EssentialWorkers \#FrontLineHeroes \\
        \hline
        4 & Brilliant this 
        No one spoke up when the dirty Socialists up north were put in lockdown but now its london suddenly it's important 
For the record, lockdowns were still the right thing to do tho http & A different perspective.. \#coronavirus http & Lockdown’s not so bad \twemoji{1f937} @ Bicester, Oxfordshire http \\
        \hline
    \caption{Set of UK tweets used in each fold for dynamic prompts.}
    \label{tab:fold_tweets_uk}
\end{longtable}

\section{Extended model results}
\label{apx:extended_model_results}
\subsection{Comparing VADER implementations}
\label{apx:comp_vader}
Our primary VADER implementation uses a translation-first approach in which tweets are translated into English before being scored with the original English VADER lexicon. This choice ensured a consistent sentiment classification pipeline across languages, since translated VADER lexicons were not available for all non-English languages in our study. We identified translated VADER lexicons only for German, French, Italian, and Portuguese.

To assess the impact of this methodological choice, we compared the translation-first approach with the available translated-lexicon implementations for these four languages. Results are presented in Table \ref{tab:vader_comp}, where values in parentheses indicate the difference relative to the translation-first approach. For F1, accuracy, precision, and recall, negative values indicate lower performance; for crossover proportion, positive values indicate lower performance, as a higher crossover proportion is undesirable.

Across the four languages for which translated lexicons were available, the translation-first approach performed comparably to or better than the translated-lexicon approach. Overall, it produced higher F1, accuracy, precision, and recall, and a lower crossover proportion. These results support our use of the translation-first VADER implementation as a consistent lexicon-based baseline across languages.

\begin{table}[!ht]
\centering
\begin{tabular}{|l|r|r|r|r|r|}
\hline
Language & F1 & Accuracy & Precision & Recall & Crossover \\
\hline
\hline
German & 0.47 (-0.04) & 0.47 (-0.05) & 0.52 (-0.02) & 0.53 (-0.02) & 0.25 (+0.04) \\
Portuguese & 0.42 (-0.02) & 0.46 (\phantom{-}0.00) & 0.43 (-0.05) & 0.45 (-0.06) & 0.16 (\phantom{ }-0.02) \\
French & 0.41 (-0.03) & 0.44 (\phantom{-}0.00) & 0.42 (-0.02) & 0.45 (-0.03) & 0.20 (+0.03) \\
Italian & 0.37 (-0.05) & 0.39 (-0.05) & 0.42 (-0.06) & 0.45 (-0.07) & 0.17 (+0.01) \\
\hline
Total & 0.42 (-0.03) & 0.44 (-0.02) & 0.45 (-0.04) & 0.47 (-0.04) & 0.20 (+0.02) \\
\hline
\end{tabular}
\caption{Macro-averaged classification metrics for applying translated VADER lexicons to the annotated dataset. Values in parentheses indicate the difference relative to the translation-first approach, where tweets are translated into English before applying the original English VADER lexicon. Relative to the translation-first approach, negative values indicate lower performance for F1, accuracy, precision, and recall, while positive values indicate lower performance for crossover proportion.}
\label{tab:vader_comp}
\end{table}

\newpage
\subsection{Relative prompt performance}
\label{apx:rel_perf}
\begin{figure}[!ht]
    \centering
\includegraphics[width=0.8\linewidth]{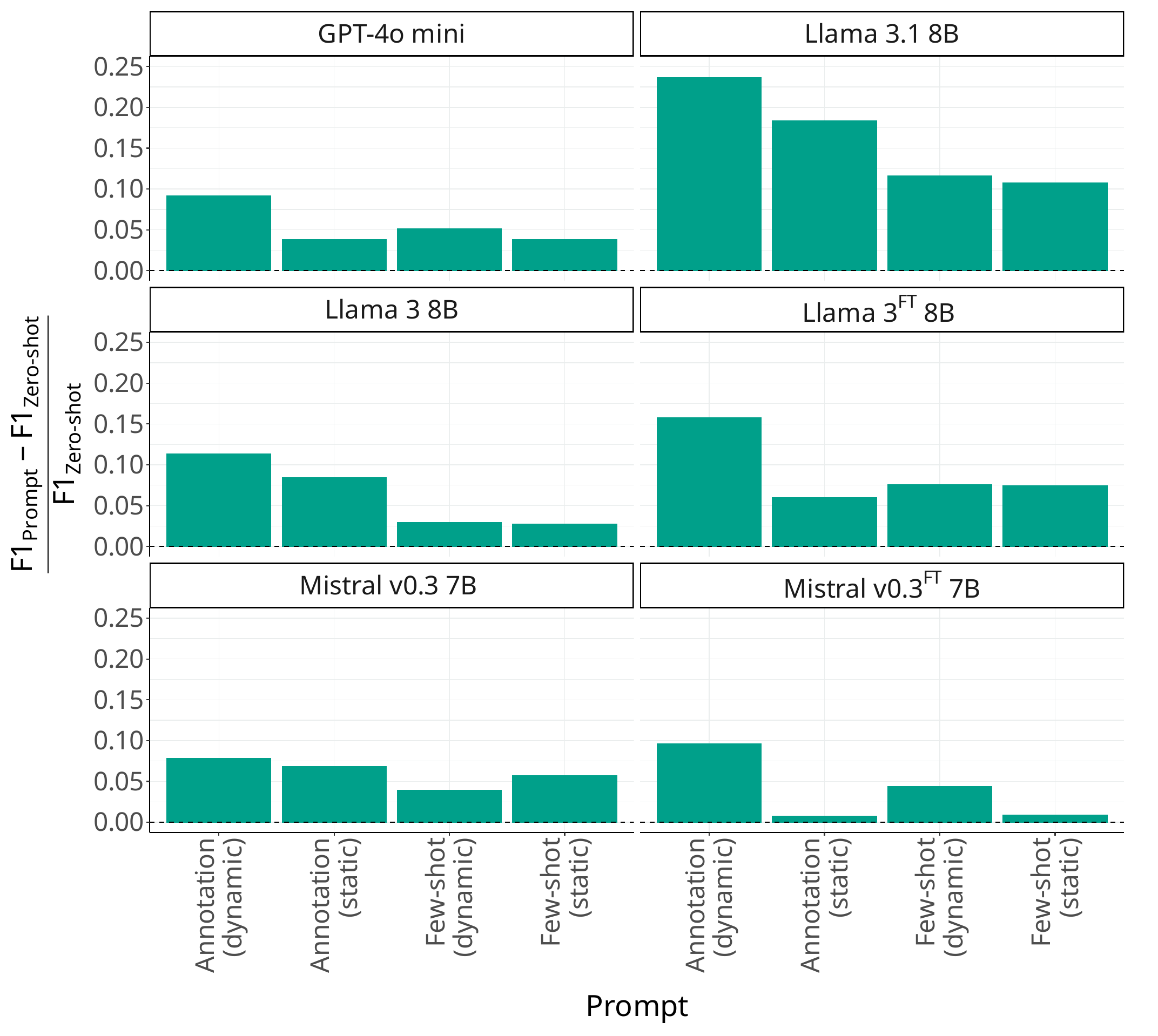}
    \caption{Comparison of the mean F1 performance of each prompt relative to the zero-shot prompt.}
    \label{apx_fig:prompt_relative}
\end{figure}

To compare the relative performance of the prompts, we used the zero-shot prompt as a baseline and calculated the percentage increase in F1 score, shown in Figure \ref{apx_fig:prompt_relative}. For off-the-shelf models, a clear monotonic pattern emerged in which annotation-style prompts consistently outperformed few-shot prompts, which in turn outperformed zero-shot prompts. In general, dynamic prompts led to better performance than static ones. An exception was Mistral v0.3 7B, where static few-shot prompts performed better than their dynamic counterpart. Interestingly, once models were fine-tuned, the distinction between dynamic and static prompts became more important; static prompts performed comparably to the zero-shot baseline, suggesting that in our application fine-tuning reduces the benefit of prompt complexity, but the benefit of country-specific examples remains.

\subsection{Generated response length}
\label{apx:output_len}
A challenge in using LLMs for classification is that their outputs are unconstrained free text, rather than fixed labels. Assigning a sentiment class, therefore, required the post-processing mapping outlined in Section \ref{sec:meth}. To evaluate the potential influence of this step and better characterise model outputs, we examined both the length and content of the generated responses.

We observed that all prompts produced responses of a similar length (character length, $\mu$=8, $\sigma$=2). Fine-tuning generally led to an increase in response length, with a more notable increase observed for country-specific language prompts. This difference cannot be explained by the classification labels themselves, as the average label length is consistent across both country-specific languages and English. For off-the-shelf models, the variation in response length across languages was less pronounced.

\begin{figure}[!ht]
    \centering    \includegraphics[width=0.8\linewidth]{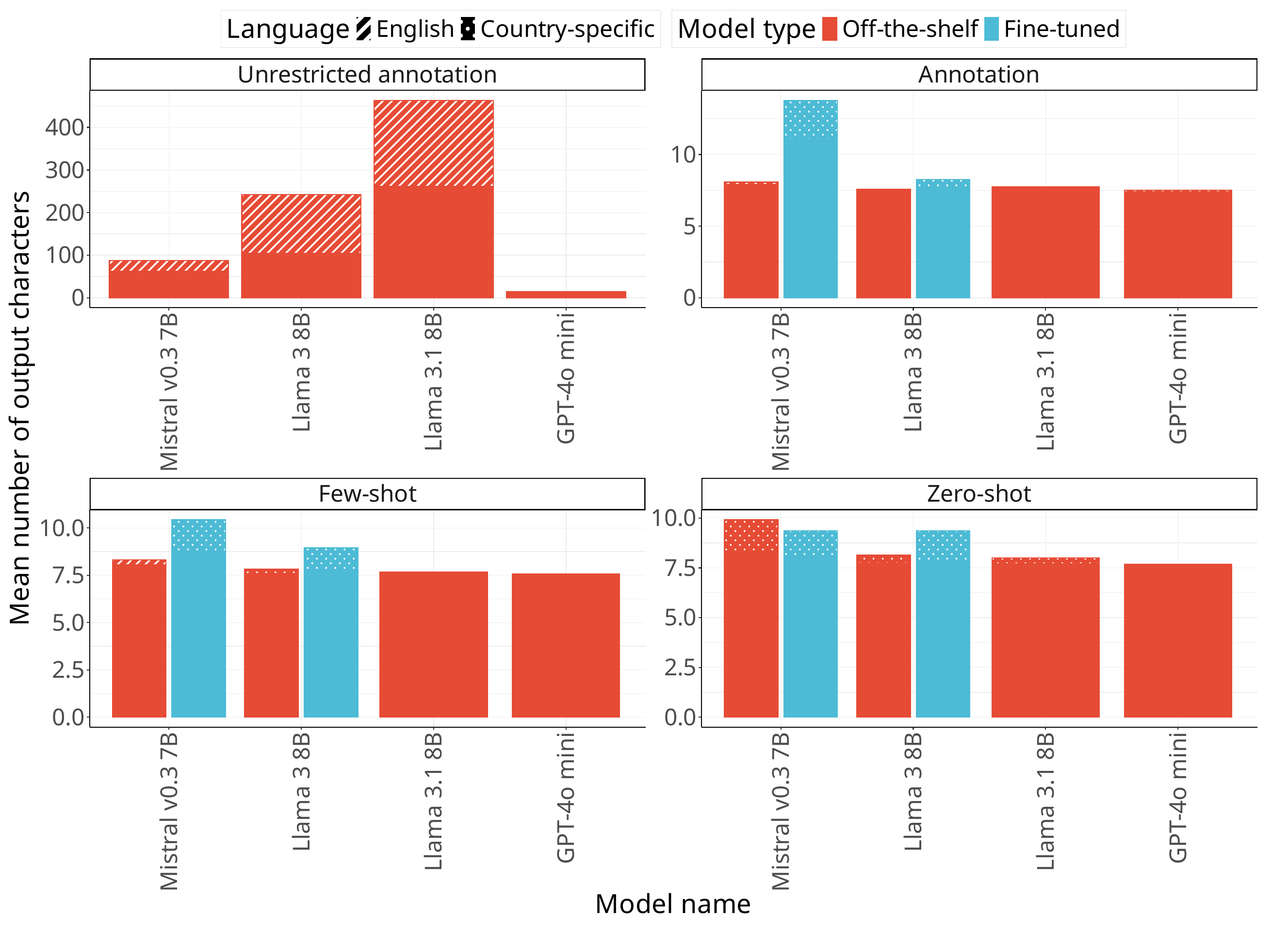}
    \caption{Mean number of output characters per model stratified by language, prompt, and model type for each prompt class. The pattern shaded on the bar indicates the additional output length for the prompt language type.}
    \label{fig:annot_length}
\end{figure}

To examine the influence of explicit statements in the prompt to restrict output, we tested a variant of the annotation prompt. This version, referred to as the unrestricted prompt,  omitted the phrase: ``Provide only a single word, the relevant category, as your response.'' This resulted in a mean response length of 156 characters and a high standard deviation ($\sigma$=156). Notably, GPT-4o mini produced shorter and more consistent responses in both scenarios, which we attribute to its ability to infer the desired response format from the prompt. Our qualitative inspection of model output revealed that the additional characters in the unrestricted responses were typically explanations added by the model, despite not being explicitly requested. In GPT-4o mini's case, the additional length was due to inclusion of the phrase ``label:'', which aligned with our prompt format. We also observed that English prompts tended to elicit longer explanations than country-specific language prompts. A detailed breakdown of response lengths across all models is provided in Figure \ref{fig:annot_length}.

In addition to the response length, we also considered the content of the response. Across all models, a classification label was found from one of the eight languages in 99.55\% of the responses. Of the remaining responses, 0.23\% did not match an exact classification, but contained a classification label as part of the word returned. An example is ``neutrale'' which contains the label neutral. ``Neutrale'' is an Italian word for neutral; this is in addition to ``neutro'', the classification label we used for neutral Italian tweets. The final 0.22\% were responses in which a classification label was not given. In many cases, this was because the model returned a related word, for example, ``hopeful'' or ``sad''. In other cases, the model refused to classify a tweet due to safety mechanisms. For instance, the following was a response from Llama 3: ``i cannot classify a tweet that contains hate speech. can i help you with anything else?''. To prevent bias, we classified all such cases as neutral. However, if response types can be reliably determined beyond the defined classification labels, performance can likely be improved by incorporating response reasoning, for example by treating hate speech as negative.

\subsection{Comparison between prompt length and wall time}
\label{apx:prompt_len_time}
Tables \ref{tab:best_results} and \ref{tab:all_results} show that annotation prompts tend to achieve higher F1 scores. However, their increased context length also leads to longer runtimes. To better understand the trade-off between prompt length and runtime, we measured the runtime of different LLMs under the prompt configurations used in our experiments. Details of our compute setup are provided in our discussion of runtime in Section \ref{subsec:recos}. 

\begin{figure}[!ht]
    \centering    \includegraphics[width=0.75\linewidth]{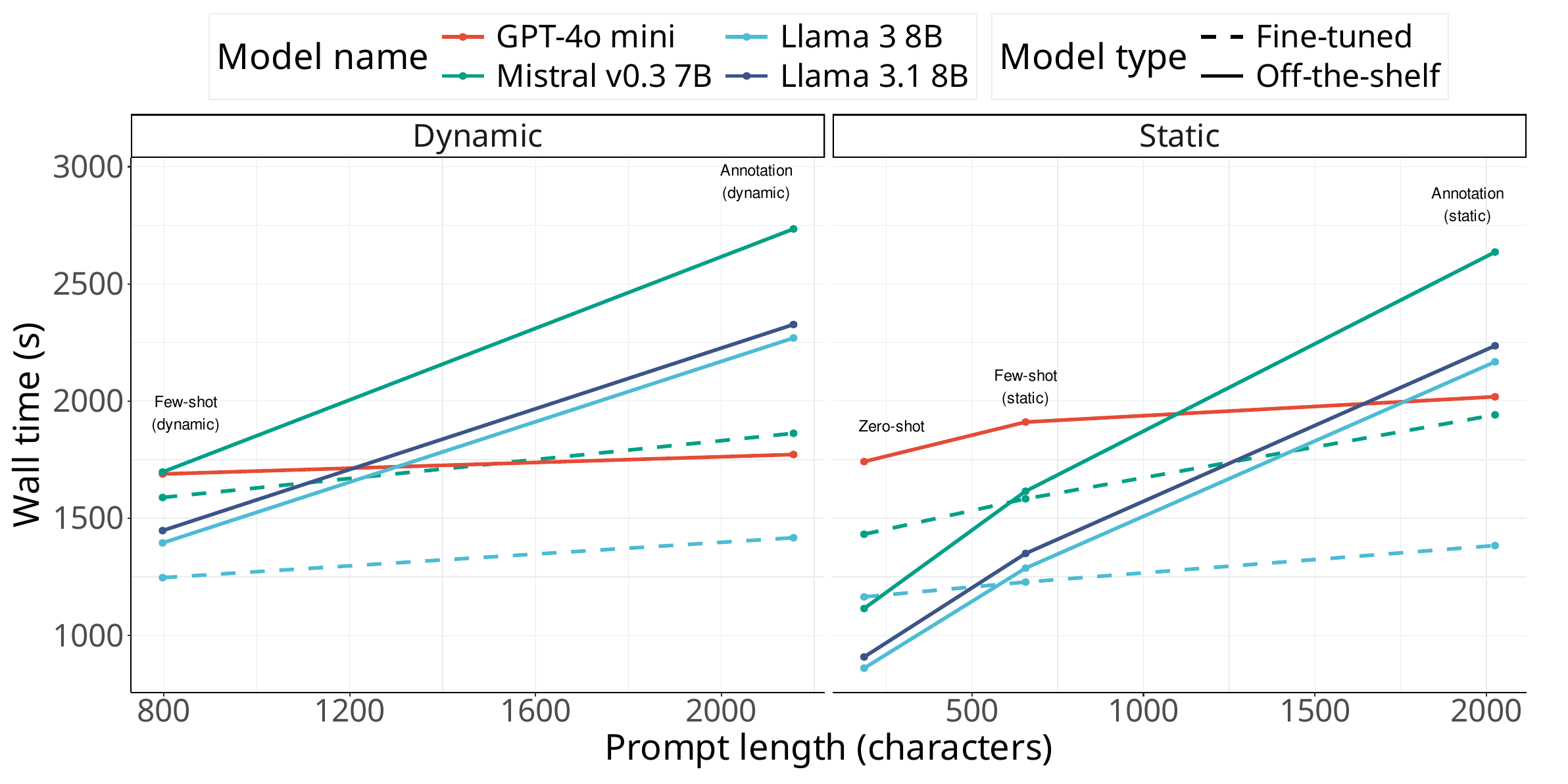}
    \caption{Scatter plot of prompt length compared with execution (wall) time with trend lines overlaid, stratified by model, for each prompt type. Note, the execution time shown is the mean of the English and non-English prompt variants.}
    \label{fig:wl_vs_pl}
\end{figure}

The results are presented in Figure \ref{fig:wl_vs_pl}, with fine-tuned models indicated by dashed lines. Dynamic and static prompts are reported separately because their preprocessing pipelines differ, introducing minor overheads prior to model execution. We found that GPT-4o mini exhibited an approximately constant runtime profile, which favours longer prompts. This is likely a consequence of its hosted setting, where prompt length introduces negligible overhead in our examples. We expect this constant profile to hold only up to a certain threshold, beyond which prompt length may impact processing time depending on the compute infrastructure used by OpenAI. For all other models, runtime scaled approximately linearly with prompt length. The gradient of increase was lower for fine-tuned models, which were initially slower than off-the-shelf models due to the overhead of adapter merging, but eventually became faster as the prompt length increased.

\subsection{Best model results without Dutch and Polish}
To ensure that our results were not biased by languages not officially supported by Llama 3.1, we recalculated performance metrics after excluding these languages. The updated results are presented in Table \ref{tab:best_results_no_nl_pl} below. This exclusion had no effect on the relative F1 scores of the Llama models. However, the F1 score for both Llama 3 and 3.1 decreased by 0.01. Notably, the optimal instruction language for the fine-tuned Llama 3 model shifted to country-specific, suggesting that its previous preference for English prompts may have been influenced by poor performance on the excluded languages when using country-specific instructions. Across the remaining models, the impact was similarly limited; however, we highlight the increase in F1 score for XLM-T$_{\text{SENT}}$ to 0.61, given its explicit lack of official support for the excluded languages.

\begin{table}[!ht]
\centering
\begin{tabular}{|l|l|r|r|r|r|r|r|}
  \hline
Model name & Prompt & F1 & Accuracy & Precision & Recall & Crossover\\ 
  \hline
  \hline
 XLM-T$_{\text{LARGE}}^\text{FT}$ & - & 0.72 & 0.76 & 0.74 & 0.72 & 0.05 \\ 
  Bernice$^{\text{FT}}$ & - & 0.71 & 0.76 & 0.72 & 0.71 & 0.06 \\ 
  Mistral v0.3$^\text{FT}$ 7B & Annotation (dynamic)[en] & 0.69 & 0.71 & 0.70 & 0.70 & 0.04 \\ 
  GPT-4o mini & Annotation (dynamic) & 0.69 & 0.73 & 0.74 & 0.69 & 0.02 \\ 
 XLM-T$_{\text{SENT}}^\text{FT}$ & - & 0.68 & 0.73 & 0.68 & 0.68 & 0.06 \\ 
  Llama 3.1 8B & Annotation (static)[en] & 0.66 & 0.70 & 0.69 & 0.67 & 0.04 \\ 
  Llama 3$^\text{FT}$ 8B & Annotation (dynamic) & 0.66 & 0.70 & 0.69 & 0.69 & 0.05 \\ 
  Llama 3 8B & Annotation (dynamic) & 0.64 & 0.68 & 0.68 & 0.67 & 0.04 \\ 
  Mistral v0.3 7B & Annotation (dynamic)[en] & 0.63 & 0.66 & 0.65 & 0.65 & 0.04 \\ 
  XLM-T$_{\text{SENT}}$ & - & 0.61 & 0.65 & 0.63 & 0.62 & 0.07 \\ 
  VADER & - & 0.48 & 0.49 & 0.50 & 0.52 & 0.18 \\
   \hline
\end{tabular}
\caption{Macro-averaged classification metrics of applying each model to the annotated dataset excluding Dutch and Polish, sorted by F1. Note, only the results are filtered, the fine-tuned models are the same and have been fine-tuned on all languages. The crossover column represents the proportion of misclassification from negative to positive and vice versa.}
\label{tab:best_results_no_nl_pl}
\end{table}

\newpage
\subsection{Predicted proportion}
\begin{table}[!ht]
\centering
\begin{tabular}{|l|l|r|r|r|}
  \hline
Model name & Prompt & Negative & Neutral & Positive \\ 
  \hline
  \hline
  XLM-T$_{\text{LARGE}}^\text{FT}$& - & 0.47 & 0.33 & 0.20 \\ 
  Mistral v0.3$^\text{FT}$ 7B & Annotation (dynamic)[en] & 0.42 & 0.34 & 0.23 \\ 
  Bernice$^{\text{FT}}$ & - & 0.47 & 0.33 & 0.20 \\ 
  GPT-4o mini & Annotation (dynamic) & 0.43 & 0.43 & 0.14 \\ 
 XLM-T$_{\text{SENT}}^\text{FT}$ & - & 0.45 & 0.34 & 0.21 \\ 
  Llama 3.1 8B & Annotation (dynamic)[en] & 0.50 & 0.31 & 0.19 \\ 
  Llama 3$^\text{FT}$ 8B & Annotation (dynamic)[en] & 0.39 & 0.32 & 0.29 \\ 
  Llama 3 8B & Annotation (dynamic) & 0.44 & 0.33 & 0.22 \\ 
  Mistral v0.3 7B & Annotation (dynamic)[en] & 0.41 & 0.37 & 0.21 \\ 
  XLM-T$_{\text{SENT}}$ & - & 0.41 & 0.42 & 0.17 \\ 
  VADER & - & 0.33 & 0.24 & 0.44 \\ 
  \hline
   \textit{True distribution} & \textit{-} & \textit{0.45} & \textit{0.33} & \textit{0.22} \\ 
   \hline 
   \end{tabular}
\caption{Predicted classification distribution for each model. For each LLM, only results for the best-performing prompt are shown. }
\label{tab:predicted_props}
\end{table}

\subsection{All model results}
\label{apx:all_results}
{
\renewcommand{\arraystretch}{1} 
\begin{longtable}{|l|l|r|r|r|r|r|}
    \hline
    Model name & Prompt & F1 & Accuracy & Precision & Recall  & Crossover\\ 
    \hline 
    \hline 
\endfirsthead

    \hline
   Model name & Prompt & F1 & Accuracy & Precision & Recall  & Crossover\\ 
    \hline
    \hline 
\endhead

\hline
\multicolumn{7}{|r|}{\textit{Continued on next page}} \\
\hline
\endfoot
\endlastfoot
    XLM-T$_{\text{LARGE}}^\text{FT}$ & - & 0.71 & 0.75 & 0.73 & 0.71 & 0.05 \\ 
  Mistral v0.3$^\text{FT}$ 7B & Annotation (dynamic)[en] & 0.70 & 0.72 & 0.71 & 0.71 & 0.04 \\ 
  Bernice$^{\text{FT}}$ & - & 0.70 & 0.74 & 0.71 & 0.70 & 0.06 \\ 
  GPT-4o mini & Annotation (dynamic) & 0.69 & 0.73 & 0.74 & 0.69 & 0.02 \\ 
  GPT-4o mini & Annotation (dynamic)[en] & 0.68 & 0.72 & 0.74 & 0.69 & 0.02 \\ 
  Mistral v0.3$^\text{FT}$ 7B & Few-shot (dynamic)[en] & 0.68 & 0.70 & 0.69 & 0.70  & 0.04 \\ 
 XLM-T$_{\text{SENT}}^\text{FT}$ & - & 0.67 & 0.72 & 0.68 & 0.68 & 0.07 \\ 
  Mistral v0.3$^\text{FT}$ 7B & Annotation (dynamic) & 0.67 & 0.69 & 0.73 & 0.69 & 0.02 \\ 
  GPT-4o mini & Few-shot (dynamic)[en] & 0.67 & 0.71 & 0.70 & 0.67 & 0.02 \\ 
  Llama 3.1 8B & Annotation (dynamic)[en] & 0.67 & 0.71 & 0.70 & 0.68 & 0.05 \\ 
  GPT-4o mini & Annotation (static) & 0.66 & 0.71 & 0.74 & 0.66 & 0.02 \\ 
  Llama 3$^\text{FT}$ 8B & Annotation (dynamic)[en] & 0.66 & 0.68 & 0.67 & 0.69 & 0.06 \\ 
  GPT-4o mini & Few-shot (static) & 0.66 & 0.70 & 0.72 & 0.65 & 0.03 \\ 
  GPT-4o mini & Few-shot (dynamic) & 0.66 & 0.70 & 0.70 & 0.66 & 0.03 \\ 
  Llama 3.1 8B & Annotation (static)[en] & 0.66 & 0.69 & 0.69 & 0.65 & 0.04 \\ 
  Mistral v0.3$^\text{FT}$ 7B & Annotation (static)[en] & 0.65 & 0.67 & 0.69 & 0.65 & 0.02 \\ 
  Llama 3 8B & Annotation (dynamic) & 0.65 & 0.68 & 0.69 & 0.68 & 0.05 \\ 
  GPT-4o mini & Few-shot (static)[en] & 0.65 & 0.69 & 0.71 & 0.64 & 0.02 \\ 
  GPT-4o mini & Annotation (static)[en] & 0.64 & 0.69 & 0.74 & 0.65 & 0.02 \\ 
  Llama 3 8B & Annotation (dynamic)[en] & 0.64 & 0.69 & 0.68 & 0.65 & 0.03 \\ 
  Mistral v0.3$^\text{FT}$ 7B & Few-shot (static)[en] & 0.64 & 0.65 & 0.67 & 0.63 & 0.03 \\ 
  GPT-4o mini & Zero-shot & 0.64 & 0.68 & 0.67 & 0.63 & 0.04 \\ 
  Llama 3$^\text{FT}$ 8B & Annotation (dynamic) & 0.64 & 0.68 & 0.69 & 0.67 & 0.08 \\ 
  Llama 3 8B & Annotation (static) & 0.64 & 0.68 & 0.69 & 0.64 & 0.03 \\ 
  Mistral v0.3 7B & Annotation (dynamic)[en] & 0.63 & 0.66 & 0.65 & 0.65 & 0.04 \\ 
  Llama 3$^\text{FT}$ 8B & Few-shot (dynamic)[en] & 0.63 & 0.66 & 0.64 & 0.64 &  0.04 \\ 
  Mistral v0.3$^\text{FT}$ 7B & Few-shot (dynamic) & 0.63 & 0.65 & 0.66 & 0.66 &  0.05 \\ 
  Mistral v0.3$^\text{FT}$ 7B & Zero-shot [en] & 0.63 & 0.64 & 0.64 & 0.64 & 0.04 \\ 
  Llama 3.1 8B & Few-shot (dynamic)[en] & 0.63 & 0.67 & 0.64 & 0.64 &  0.05 \\ 
  Mistral v0.3$^\text{FT}$ 7B & Few-shot (static) & 0.62 & 0.65 & 0.65 & 0.63 &  0.03 \\ 
  Mistral v0.3$^\text{FT}$ 7B & Zero-shot & 0.62 & 0.65 & 0.64 & 0.64 &  0.05 \\ 
  GPT-4o mini & Zero-shot [en] & 0.62 & 0.68 & 0.68 & 0.61 &  0.04 \\ 
  Llama 3.1 8B & Annotation (dynamic) & 0.62 & 0.68 & 0.68 & 0.63 &  0.03 \\ 
  Mistral v0.3 7B & Annotation (static)[en] & 0.62 & 0.65 & 0.66 & 0.62 &  0.03 \\ 
  Llama 3 8B & Annotation (static)[en] & 0.62 & 0.66 & 0.68 & 0.62 &  0.03 \\ 
  Mistral v0.3 7B & Few-shot (static)[en] & 0.62 & 0.65 & 0.63 & 0.62 &  0.05 \\ 
  Mistral v0.3 7B & Few-shot (dynamic)[en] & 0.61 & 0.65 & 0.63 & 0.63 &  0.05 \\ 
  Mistral v0.3$^\text{FT}$ 7B & Annotation (static) & 0.61 & 0.64 & 0.70 & 0.63 &  0.03 \\ 
  Llama 3 8B & Few-shot (dynamic)[en] & 0.61 & 0.67 & 0.64 & 0.62 &  0.04 \\ 
  Mistral v0.3 7B & Annotation (dynamic) & 0.61 & 0.65 & 0.65 & 0.63 &  0.04 \\ 
  Mistral v0.3 7B & Annotation (static) & 0.61 & 0.65 & 0.66 & 0.62 &  0.04 \\ 
  Llama 3$^\text{FT}$ 8B & Annotation (static) & 0.60 & 0.65 & 0.63 & 0.60 & 0.05 \\ 
  Llama 3 8B & Few-shot (static) & 0.60 & 0.65 & 0.64 & 0.62 &  0.05 \\ 
  Llama 3$^\text{FT}$ 8B & Few-shot (static)[en] & 0.60 & 0.64 & 0.62 & 0.61 &  0.05 \\ 
  Mistral v0.3 7B & Few-shot (static) & 0.60 & 0.64 & 0.62 & 0.61 &  0.05 \\ 
  Llama 3$^\text{FT}$ 8B & Few-shot (static) & 0.60 & 0.65 & 0.63 & 0.64 & 0.08 \\ 
  Llama 3 8B & Zero-shot [en] & 0.59 & 0.64 & 0.62 & 0.59 &  0.05 \\ 
   XLM-T$_{\text{SENT}}$ & - & 0.59 & 0.63 & 0.62 & 0.60 & 0.07 \\ 
  Mistral v0.3 7B & Zero-shot [en] & 0.59 & 0.63 & 0.59 & 0.61 & 0.06 \\ 
  Llama 3 8B & Few-shot (static)[en] & 0.59 & 0.64 & 0.64 & 0.59 & 0.04 \\ 
  Llama 3$^\text{FT}$ 8B & Annotation (static)[en] & 0.58 & 0.63 & 0.61 & 0.59 & 0.06 \\ 
  Mistral v0.3 7B & Few-shot (dynamic) & 0.58 & 0.63 & 0.61 & 0.60 & 0.05 \\ 
  Llama 3 8B & Few-shot (dynamic) & 0.58 & 0.65 & 0.63 & 0.60 &0.06 \\ 
  Llama 3.1 8B & Few-shot (static)[en] & 0.58 & 0.63 & 0.65 & 0.59 &  0.03 \\ 
  Llama 3.1 8B & Annotation (static) & 0.58 & 0.66 & 0.70 & 0.59  & 0.03 \\ 
  Llama 3.1 8B & Zero-shot [en] & 0.58 & 0.64 & 0.63 & 0.58 & 0.05 \\ 
  Llama 3$^\text{FT}$ 8B & Few-shot (dynamic) & 0.57 & 0.62 & 0.59 & 0.60  & 0.07 \\ 
  Llama 3.1 8B & Few-shot (static) & 0.57 & 0.63 & 0.66 & 0.58 &  0.04 \\ 
  Llama 3 8B & Zero-shot & 0.57 & 0.62 & 0.60 & 0.58 &  0.06 \\ 
  Mistral v0.3 7B & Zero-shot & 0.56 & 0.61 & 0.59 & 0.58 &  0.07 \\ 
  Llama 3$^\text{FT}$ 8B & Zero-shot & 0.56 & 0.60 & 0.57 & 0.58 & 0.06 \\ 
  Llama 3$^\text{FT}$ 8B & Zero-shot [en] & 0.56 & 0.61 & 0.59 & 0.56 &  0.04 \\ 
  Llama 3.1 8B & Few-shot (dynamic) & 0.54 & 0.61 & 0.61 & 0.56 &  0.04 \\ 
  VADER & - & 0.48 & 0.50 & 0.51 & 0.52 & 0.18 \\ 
  Llama 3.1 8B & Zero-shot & 0.46 & 0.56 & 0.55 & 0.50 & 0.07 \\  
   \hline

\caption[Performance metrics of applying each model and prompt to the annotated dataset]{Macro-averaged classification metrics of applying each model to the annotated dataset, sorted by F1. The crossover column represents the proportion of misclassification from negative to positive and vice versa.} 
\label{tab:all_results}
\end{longtable}
}

\end{document}